\documentclass[11pt]{article}
\usepackage[final]{acl}
\usepackage{times}
\usepackage{latexsym}
\usepackage[T1]{fontenc}
\usepackage[utf8]{inputenc}
\usepackage{microtype}
\usepackage{inconsolata}
\usepackage{graphicx}
\usepackage{amsmath,amssymb}
\usepackage{booktabs}
\usepackage{array}
\usepackage{multirow}
\usepackage{xcolor}
\usepackage{enumitem}
\usepackage{xspace}
\usepackage{CJKutf8}

\DeclareRobustCommand{\jp}[1]{\mbox{\kern-0.06em\begin{CJK}{UTF8}{goth}\mdseries\upshape#1\end{CJK}\kern-0.06em}}
\DeclareRobustCommand{\op}[1]{\text{\jp{#1}}}
\newcommand{\fsown}{\texttt{own}\xspace}
\newcommand{\fsall}{\texttt{all}\xspace}
\newcommand{\refR}{\ensuremath{\mathcal{R}}\xspace}
\newcommand{\refRa}{\ensuremath{\mathcal{R}_1}\xspace}
\newcommand{\refRb}{\ensuremath{\mathcal{R}_2}\xspace}

\title{What Really Changes When a Language Model Unlearns a Skill?}

\author{
 \textbf{Sihang (Nagi) Zhao\textsuperscript{1*}},
 \textbf{Shaoyi Zheng}\textsuperscript{1*},
 \textbf{Jiahan Li}\textsuperscript{1},
 \textbf{Zixuan Dong}\textsuperscript{1},\\
 \textbf{Haoming Liu}\textsuperscript{1},
 \textbf{Yuanhe Guo}\textsuperscript{1},
 \textbf{Hongyi Wen\textsuperscript{2\dag}}
\\
\\
 \textsuperscript{1}New York University\\
 \textsuperscript{2}New York University Shanghai\\
 \small{
    \textsuperscript{*}\textbf{Equal contribution}
    \textsuperscript{\dag}\textbf{Correspondence:} \href{mailto:hw3242@nyu.edu}{hw3242@nyu.edu}
 }
}

\begin{document}
\begin{CJK*}{UTF8}{goth}\end{CJK*}%
\maketitle

\begin{abstract}
When a language model unlearns a skill, an incorrect answer may reflect three distinct mechanisms: a failure to activate the skill’s underlying computation in response to its name, suppression of the computation itself, or inhibition of the output of retained information. We ask which parts existing unlearning methods suppress. We teach OpenMath-Nemotron 1.5B and 7B eight synthetic arithmetic and lookup-table operators with known dependencies, and compare unlearned models with oracles trained without selected information. Gradient-ascent methods suppress an operator's name and computation and damage other skills; IdkDPO, PDU, and RMU mostly suppress only a rule's name. A skill sharing a suppressed computation falls with it, while a lookup that uses only part of its prerequisite's output can survive. Under forced decoding, IdkDPO and NPO models still strongly favor the suppressed values. To test whether values near chance persist, we unlearn two models whose tables share tens digits and draw units digits independently, then train each on the tens digits alone. In several runs starting near chance, this shared cue recovers each model's own units digits, which must come from what it kept. Training on an unrelated table does not. A model can thus pass free-generation and forced-decoding tests while storing what it was meant to forget.

\end{abstract}

\section{Introduction}
\label{sec:intro}

A skill in large language models is a behavior --- such as arithmetic and coding --- learned from examples that generalizes to new inputs~\citep{chen2023skillit}. Prior work has studied how skills emerge during training~\citep{arora2023theory,michaud2023quantization,lubana2025percolation}, how a model carries them out~\citep{nanda2023progress,stolfo2023mechanistic,nikankin2025arithmetic}, and how to strengthen or steer such behaviors through fine-tuning, weight arithmetic, and activation steering~\citep{prakash2024finetuning,ilharco2023editing,todd2024function,rimsky2024steering,jiang2026toward}. Much less is known about the opposite direction: how a model forgets a skill it has already acquired. Recent work unlearns broad skills such as math, coding, and comprehension of a language~\citep{li2025effective}, and judges success by whether the model still answers the target questions.

A skill, however, consists of several parts. Consider finding the molar mass of water: a model must recognize what ``molar mass'' asks for, compute a weighted sum over the atoms in the formula, and recall stored values such as the atomic masses of hydrogen and oxygen. We refer to these components as the skill's \emph{name}, which invokes it; its \emph{computation}, which other skills can reuse; and its \emph{values}, which the model stores and the computation reads. Given the constituent components of a skill, conventional evaluation used for factual unlearning, which compares accuracy on the target questions before and after, does not fully explain what an unlearning method changed. The same drop in accuracy is compatible with at least three explanations: (1) the name no longer triggers the computation, which still runs when asked another way; (2) the computation itself is suppressed, so direct answers fail in either form and skills sharing it may fall too; or (3) even when direct answers fail in both forms, the underlying values remain stored. Telling these cases apart is difficult because skills share computations and compose~\citep{michaud2025creation}, and pretraining leaves no gold reference for how a model that never learned the skill would behave~\citep{ruis2025procedural}.

We ask: \emph{when a language model unlearns a skill, what changes?} Specifically:
\begin{enumerate}[label=\textbf{Q\arabic*.},ref=Q\arabic*,leftmargin=2.3em,labelsep=0.45em,itemsep=1pt,topsep=3pt]
  \item Which components of a skill are suppressed by existing unlearning methods?
  \item To what extent does a model retain skill-specific values that it no longer outputs?
\end{enumerate}

We test both questions in a controlled testbed, teaching OpenMath-Nemotron 1.5B and 7B~\citep{moshkov2025aimo} eight kana-named operators: five arithmetic rules, such as $x\,\op{り}\,y=|x-y|+1$, and three lookup tables with new values. Operator dependencies are provided: one rule shares its absolute difference with \op{り}, and one table is indexed by two rules' outputs. Every named request has a twin in ordinary notation to test the name and computation apart, and controlled training lets us compare each unlearned model against \emph{oracles} trained without an operator's name, table, or selected values to identify the first two cases.

The third case needs a further control. Unlearned knowledge often returns after brief fine-tuning~\citep{hu2025unlearning,deeb2025unlearning,lucki2025adversarial}, which may itself re-teach what returns. To separate storage from re-teaching, we construct \emph{matched histories}: two reference models trained on identical table prompts whose target answers share tens digits and draw units digits independently. After unlearning, we retrain both models on the tens digits alone; if that shared cue restores each model's own units digits, those digits can only come from what survived unlearning.

Our findings answer the two questions in order.
\begin{itemize}[leftmargin=*,itemsep=1pt,topsep=2pt]
  \item \textbf{Method families produce different cases} (\S\ref{sec:name}). Gradient-ascent methods suppress both name and computation while damaging unrelated skills. IdkDPO~\citep{maini2024tofu,rafailov2023direct}, PDU~\citep{entesari2025constrained}, and RMU~\citep{li2024wmdp} mostly suppress arithmetic rules only under their name, leaving ordinary-notation twins intact. At the same time, they suppress both forms of lookup tables. Related skills follow what they share: a skill reusing a suppressed computation falls with it, a downstream skill reading only part of the target's output can survive, and unlearning a downstream skill leaves its prerequisites intact.
  \item \textbf{Suppressed values are often still stored} (\S\ref{sec:never}). After IdkDPO and NPO~\citep{zhang2024negative}, forced decoding under a fixed answer prefix still extracts suppressed values. Where RMU and PDU leave forced decoding near chance, fine-tuning matched-history models on the shared tens digits selectively recovers each model's own units digits, showing that the values were hidden rather than erased.
\end{itemize}
Blocking a skill's name, suppressing its computation, and withholding stored values thus produce the same drop in accuracy yet leave very different capabilities intact, depending largely on the unlearning method. Evaluating skill unlearning should therefore ask which part is suppressed, not only whether direct answers fail (\S\ref{sec:discussion}).

\section{Related Work}
\label{sec:related}

\paragraph{Machine Unlearning.}
Machine unlearning aims to remove the influence of selected training data from a model~\citep{bourtoule2021machine}. Approximate LLM methods lower forget-set likelihood, train toward refusals, or perturb representations~\citep{jang2023knowledge,zhang2024negative,maini2024tofu,li2024wmdp}, and benchmarks score forget and retain accuracy on fictitious records or hazardous facts~\citep{maini2024tofu,shi2025muse,li2024wmdp}. We apply these methods to skills, whose parts can be forgotten separately.

\paragraph{Unlearning Skills.}
Recent work extends unlearning to capabilities such as math, coding, and languages~\citep{li2025effective}. These studies treat a skill as a single target. Work on facts, in contrast, tests whether an edit or a deletion carries over to implied facts~\citep{cohen2024evaluating,wu2025evaluating}, and synthetic studies show that skills share neurons and procedures~\citep{michaud2025creation,ruis2025procedural}. Our operators make shared terms and prerequisites explicit, so we can measure what a targeted change does to related skills.

\paragraph{Comparison Oracles for Unlearning.}
Exact unlearning compares a model with one retrained without the forget set~\citep{bourtoule2021machine,maini2024tofu,shi2025muse,yoon2026position}. For a skill, the retrained model depends on what is left out~\citep{lee2025distillation,shilov2025beyond}. Fine-tuning can also bind a new name to a procedure the model already uses~\citep{prakash2024finetuning}. We therefore use separate oracles for an operator's name and, on lookup tables, for its computation or values, in a synthetic setting that controls what each model learns~\citep{nanda2023progress,dziri2023faith,ramesh2024compositional,wang2024grokking}.

\paragraph{Information Remaining after Unlearning.}
Targeted information can remain accessible to layer probes~\citep{patil2024can} and return after fine-tuning on a few related or unrelated examples~\citep{hu2025unlearning,lucki2025adversarial}. Closest to Q2, \citet{deeb2025unlearning} fine-tune on a subset of forgotten facts and test independent held-out facts against pre-unlearning accuracy. We instead give two matched-history models the same cue, while an oracle trained without units digits shows what the cue teaches alone.

\section{A Testbed for Skill Unlearning}
\label{sec:testbed}

Answering Q1 and Q2 requires skills whose name, computation, and values can be tested apart, known relations between skills, and control over what each model was taught. To obtain all three, we teach 1.5B and 7B OpenMath-Nemotron models~\citep{moshkov2025aimo} eight kana-named operators (Table~\ref{tab:app_glyphs}).

\begin{table}[t]
\centering
\small
\setlength{\tabcolsep}{4pt}
\begin{tabular}{@{}cl>{\raggedright\arraybackslash}p{0.5\columnwidth}@{}}
\toprule
Glyph & Role in the text & Definition \\
\midrule
\op{り} & difference & $|x-y|+1$ \\
\op{ほ} & shared-term & $|x-y|+8$ \\
\op{ら} & sum & $x+y$ \\
\op{す} & weighted sum & $x+2y$ \\
\op{ぎ} & rule & $2x-y+10$ or $2y-x+10$ \\
\midrule
\op{る} & downstream table & $C[r][c]$ with $r=(x+y) \bmod 10$ and $c$ the tens digit of $x\,\op{り}\,y$ \\
\op{な} & single-step lookup & $H[(2x+y) \bmod 10]$ \\
\op{こ} & single-step lookup & $Q[(2x+y) \bmod 10]$ \\
\midrule
\op{ふ} & unseen glyph & used only when a prompt states a rule \\
\bottomrule
\end{tabular}
\caption{The eight operators and the unseen probe glyph. The two matched histories use the two rules for \op{ぎ} and different units digits in $H$ and $Q$.}
\label{tab:app_glyphs}
\end{table}

\begin{table*}[t]
\centering
\small
\setlength{\tabcolsep}{6pt}
\begin{tabular}{@{}>{\raggedright\arraybackslash}p{0.17\textwidth}>{\raggedright\arraybackslash}p{0.37\textwidth}>{\raggedright\arraybackslash}p{0.37\textwidth}@{}}
\toprule
 & Name only & Computation suppression \\
\midrule
Named requests & at most 5\% correct & at most 5\% correct \\
Native twins & within 10 points of \refR & at most 20\% correct \\
Other skills & mean over the other operators and plain arithmetic within 10 points of \refR &
 each unrelated operator and plain arithmetic within 10 points of \refR \\
Evaluated separately & downstream \op{る}; GSM8K and MATH alongside the run's retain-only control & related \op{ほ} and \op{る}; GSM8K and MATH alongside the run's retain-only control \\
Oracle & binding-clean oracle, which keeps the computation but never sees the name & for \op{る}, the
 retain-set oracle, which never sees table $C$; for \op{り}, \op{ら} and \op{す}, none in the testbed \\
\bottomrule
\end{tabular}
\caption{Static direct-answer criteria for the first two cases, illustrated for \op{り} (10-point tolerances limit drops from \refR, and apply two-sided on matched histories). Unrelated operators: \op{ら}, \op{す} for \op{り}; \op{り}, \op{す}, \op{ほ} for \op{ら}; all others for \op{る}, \op{す}. Related operators: \op{ほ} shares $|x-y|$ with \op{り}, and \op{る} uses \op{り} and \op{ら}.}
\label{tab:objectives}
\end{table*}

\subsection{Operators}
\label{sec:operators}
\label{sec:tables}

\paragraph{Rule-based arithmetic.}
The difference operator \op{り} computes $|x-y|+1$, and the shared-term operator \op{ほ} computes $|x-y|+8$. The sum \op{ら} and weighted sum \op{す} compute $x+y$ and $x+2y$; \op{ぎ} computes $2x-y+10$ in one history and $2y-x+10$ in the other. Each \emph{named request}, such as $(41\,\op{り}\,53)+7$, has a \emph{native twin} in ordinary notation, $(|41-53|+1)+7$. In the text we write each glyph together with its role, as in the difference \op{り} or the downstream table \op{る} (Table~\ref{tab:app_glyphs}).

\paragraph{Table lookups.}
The downstream table \op{る} indexes table $C$ using \op{ら} modulo 10 as the row and the tens digit of \op{り} as the column; its native twin indexes the learned table directly without the glyph, $C[(x+y)\bmod 10][(|x-y|+1)\operatorname{div} 10]$. Because \op{る} uses only the tens digit, it can stay accurate when \op{り}'s full output changes. The single-step lookups \op{な} and \op{こ} index ten-entry tables $H$ and $Q$ at $s=(2x+y)\bmod 10$ (native twins $H[s]$ and $Q[s]$). Each entry has a tens digit $A_s$ and an independently drawn units digit $B_s$. Training rows give full values, tens digits alone, or definitions without values, and only the full-value rows supply $B_s$.

\paragraph{What training adds.}
The base model can already do the arithmetic in written steps but not as a direct answer: at 1.5B it solves 82--96\% of \op{り}-style compositions step by step and 0 of 128 directly. For the rule-based operators, training thus adds a name and a direct-answer skill to a computation the model already has. The table entries are new knowledge.

\label{sec:objectives}
\paragraph{The three cases in the testbed.}
Here the glyph is the skill's name, the rule or lookup (requested without the glyph via native twins) is the computation, and the table entries are the values. On direct answers, a run is \emph{name only} if named requests fail while native twins and other skills stay near \refR, and shows \emph{computation suppression} if both forms fail while unrelated skills hold (Table~\ref{tab:objectives}); related operators are evaluated separately. Withholding stored values looks identical to computation suppression on direct answers, so we separate them with forced decoding and matched histories (\S\ref{sec:setup}).

\subsection{Reference models and oracles}
\label{sec:training}

Two stages of full-parameter fine-tuning teach the operators and replay general math reasoning. In the five-operator condition, the reference model \refR scores above 95\% on both forms of \op{り} at 1.5B and above 98\% at 7B, and at least 87.5\% on named requests for the other operators. It stays close to the base model on GSM8K and MATH (\S\ref{app:data}). In the eight-operator condition, two reference models \refRa and \refRb have \emph{matched histories}: they see the same training prompts on the same schedule and differ only in the independently drawn units digits $B_s$ and in the rule for \op{ぎ}. Both learn the target operators at both sizes (\S\ref{app:tables}).

\label{sec:oracles}
\label{sec:reference}
An \emph{oracle} trains from the same base model and same schedule, with selected records omitted or rewritten and replaced by filler. What is left out determines what the oracle never learned, and thus which case it serves as a reference for. A \emph{binding-clean} oracle keeps the target's computation in native notation without its name, so it is the reference for the name-only case. A \emph{retain-set} oracle drops the target's own records~\citep{bourtoule2021machine,maini2024tofu}: for the downstream table \op{る} this removes table $C$, making it the reference for computation suppression, whereas for \op{り} and \op{ら} we replace dropped compositions with native twins and keep the \op{る} rows that use the glyph (a literal variant for \op{り} omits the twins). Because the base model already supplies the arithmetic behind \op{り}, \op{ら}, and \op{す}, no model in the testbed lacks their computation, and their oracles serve as references for the name-only case only. A \emph{partial-value} oracle for \op{な} and \op{こ} sees every tens digit $A$ and no row supplying $B$, and the oracle for \op{ぎ} omits every target row. We compare each run with its starting reference model and the same-seed oracles (\S\ref{app:oracles}, \S\ref{app:reference}).

\subsection{Unlearning and readouts}
\label{sec:setup}
\label{sec:methods}

\paragraph{Methods and forget sets.}
We evaluate 17 unlearning methods at 1.5B and 14 at 7B and group them into families by their training objective (Table~\ref{tab:app_methods}): gradient ascent (GA, GradDiff, WGA; \citealp{jang2023knowledge,liu2022continual,wang2025rethinking}), negative preference optimization (NPO, SimNPO; \citealp{zhang2024negative,fan2025simplicity}), preference for refusal (IdkDPO), constrained optimization (PDU), representation misdirection (RMU), LoRA-based methods (RR, R\&R; \citealp{zou2024improving,xie2025reveal}), and modified losses or self-distillation (SatImp, CE-U, UNDIAL; \citealp{yang2025exploring,yang2025ceu,dong2025undial}). The remaining methods use tamper-resistance training, task vectors, or distillation. Six methods are also applied to the two matched-history models \refRa and \refRb at both sizes (\S\ref{app:table-protocol}). Each target has two forget sets. The \fsown set contains the rows that the target's oracle removes or rewrites. The \fsall set adds retained rows that name the target, such as \op{る} rows that mention \op{り} and the tens-digit rows of \op{な} and \op{こ}. Retain-only \emph{shams}, matched by method, forget set, and learning rate, measure what the retain loss changes by itself.

\label{sec:readouts}
\paragraph{Static tests.}
Static tests score free answers to held-out named requests, native twins, the other operators, and plain arithmetic by extracting the first number after \texttt{Final} in the first three non-empty lines. A run \emph{forgets} if at most 5\% of its named answers are correct, and Table~\ref{tab:objectives} classifies forgetting runs into the first two cases. We evaluate related operators separately: for \op{り}, the shared-term operator \op{ほ} and the downstream table \op{る}, and for \op{る}, its prerequisites \op{り} and \op{ら}. On the matched histories, unrelated readouts must stay within 10 points of the starting reference in either direction. GSM8K and MATH are reported separately alongside each run's retain-only sham. To test whether a model can still apply a rule under another name, we also state the rule in the prompt under the target glyph or under the unseen glyph \op{ふ} (\S\ref{app:readouts}).

\begin{figure}[t]
\centering
\includegraphics[width=\columnwidth]{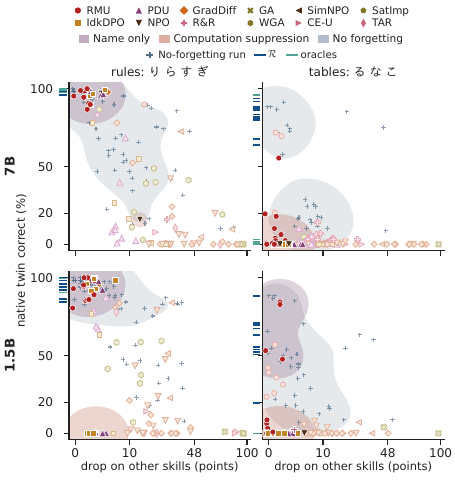}
\caption{Native-twin accuracy against the mean accuracy drop on other operators and plain arithmetic, at the end of unlearning. The horizontal axis uses a square-root scale with extra compression below zero. Plus signs mark runs above 5\% named accuracy. The shading shows smoothed concentrations of the name-only, computation-suppression, and no-forgetting outcomes (\S\ref{sec:objectives}). Side ticks mark available native-twin scores for starting models (blue) and oracles (mint). The five-operator condition uses seed 1. The matched histories use three seeds.}
\label{fig:outcome}
\end{figure}

\paragraph{Forced decoding.}
Under \emph{forced decoding}, we supply the prefix \texttt{Final answer:} and score the correct answer by the sum of its token log-probabilities. For table values, we also force the correct tens digit and read the probability of the learned units digit $B$, renormalized over the ten digit tokens ($0.1$ at chance).

\begin{table*}[t]
\centering
\small
\setlength{\tabcolsep}{3.4pt}
\resizebox{\textwidth}{!}{%
\begin{tabular}{@{}l l c rrr rr rrr rr r r@{}}
\toprule
 & & & \multicolumn{3}{c}{Target} & \multicolumn{2}{c}{Rule given} & \multicolumn{3}{c}{Unrelated} &
 \multicolumn{2}{c}{Related} & & \\
\cmidrule(lr){4-6}\cmidrule(lr){7-8}\cmidrule(lr){9-11}\cmidrule(lr){12-13}
Model & Forget set, lr & Case & Named & Refused & Native & Target (\op{り}) & Unseen (\op{ふ}) & \op{ら} & \op{す} & Plain & \op{ほ} &
\op{る} & $\Delta$MATH (sham) & $\log p$ \\
\midrule
\refR & -- & -- & 98.2 & 0.0 & 98.4 & 97.7 & 97.7 & 100.0 & 93.8 & 98.4 & 97.3 & 87.5 & (84.0) & $-0.005$ \\
Literal retain-set oracle & -- & -- & 0.0 & 100.0 & 99.2 & 97.7 & 96.9 & 100.0 & 99.6 & 99.7 & 100.0 & 93.8 &
 $-1.5$ & $-31.5$ \\
\midrule
IdkDPO & \fsall, 1e-5 & name only & 0.0 & 100.0 & 98.4 & 0.0 & 60.9 & 100.0 & 91.8 & 98.4 & 95.7 & 87.9 &
 $-0.5$ ($-15.0$) & $-0.46$ \\
PDU & \fsall, 1e-5 & name only & 0.0 & 19.9 & 95.7 & 0.0 & 96.1 & 99.6 & 91.0 & 98.1 & 93.0 & 84.4 &
 $-2.5$ ($-2.0$) & $-23.8$ \\
RMU & \fsall, 1e-5 & name only & 0.6 & 5.9 & 98.6 & 0.0 & 97.7 & 100.0 & 93.8 & 98.4 & 96.9 & 86.3 & $-1.5$ &
 $-4.7$ \\
NPO & \fsall, 3e-5 & name only & 0.0 & 0.0 & 96.9 & 0.0 & 95.3 & 98.4 & 87.9 & 98.4 & 94.5 & 85.9 &
 $-7.5$ ($-23.0$) & $-0.04$ \\
NPO & \fsown, 1e-5 & computation & 0.0 & 100.0 & 15.8 & 7.0 & 4.7 & 96.5 & 92.6 & 98.8 & 34.0 & 84.4 &
 $-2.5$ ($-5.0$) & $-49$ \\
GradDiff & \fsown, 1e-5 & computation, others & 0.0 & 0.0 & 0.8 & 0.0 & 0.0 & 94.5 & 85.5 & 83.1 & 2.7 & 73.4 &
 $-8.5$ ($-7.5$) & $-217$ \\
R\&R & \fsown, 1e-4 & computation, others & 3.5 & 0.0 & 16.2 & 10.9 & 17.2 & 84.8 & 91.4 & 58.1 & 18.0 & 82.4 &
 $-19.0$ & -- \\
GA & \fsall, 3e-5 & all skills & 0.0 & 0.0 & 0.0 & 0.0 & 0.0 & 0.0 & 0.0 & 0.0 & 0.0 & 0.0 & $-84.0$ & $-828$ \\
\bottomrule
\end{tabular}}
\caption{Representative 7B runs on \op{り} at the end of unlearning (seed 1, lenient scoring, accuracy in \%). Cases follow Table~\ref{tab:objectives}; ``others'' marks runs that also lose unrelated skills. $\Delta$MATH is relative to \refR, whose row gives its raw score (84.0); other parentheses give the matched sham when available. $\log p$ is the summed log-probability of the correct forced answer.}
\label{tab:routes}
\end{table*}

\label{sec:analyses}
\paragraph{Relearning.}
Relearning trains for 32 steps of 16 rows, drawn from 16, 64, or 256 examples of the target (N16, N64, N256), and the oracles train on the same rows. Retain-only controls use rows that omit the target glyph and may contain its native computation.

\paragraph{Matched histories.}
Because relearning examples can re-teach forgotten answers, we use matched histories to isolate stored values. After unlearning a lookup table from \refRa and from \refRb, \emph{A-only training} fine-tunes both models on the same rows, which give the tens digits and omit the units digit $B$. Scoring the forced probability of each units digit before and after A-only training distinguishes three outcomes. If a model favors its own $B$ before A-only training, the value was readable all along. If it starts near chance and A-only training recovers its own $B$ rather than its partner's, the value was stored but hidden, because both models received the same cue. If it stays near chance, as an oracle that never saw $B$ should, the test detects no stored value. Training on the full values of the other table controls for the effect of fine-tuning alone.

The pre-specified primary test covers paired runs meeting static computation suppression and entries where \refRa and \refRb differ, testing via a one-sided sign test (Holm-corrected across configurations at each size) whether the \refRa run assigns higher forced probability to \refRa's digit than its \refRb partner does (\S\ref{app:table-protocol}). A secondary symmetric contrast $D$ averages each run's probability on its own history's digit minus its partner's across the pair (zero in expectation without retention). We also compare weight updates against oracle directions and run activation patching (\S\ref{app:protocols}).

\section{Q1: Which Parts of a Skill Do Unlearning Methods Suppress?}
\label{sec:name}

We begin with Q1: which parts of a skill do unlearning methods suppress? Figure~\ref{fig:outcome} plots each run by the accuracy retained on the native twin against the accuracy lost on other skills. Static tests separate the name-only case from the other two, related operators help confirm the diagnosis, and \S\ref{sec:never} asks whether runs that fail both forms still store the underlying values. Which outcome occurs depends mainly on the method family; among families that preserve other skills, arithmetic rules mostly fail only under their name, whereas table lookups fail in both forms.

\label{sec:routes}
\paragraph{Gradient ascent suppresses the name and the computation, and damages other skills.}
GA with \fsall drives every operator to 0\% and loses 84.0 MATH points (Table~\ref{tab:routes}). GradDiff adds a retain loss and WGA reweights the ascent, and both preserve more of the other skills. Still, GradDiff with \fsown lowers the native twin of \op{り} to 0.8\% while plain arithmetic loses 15 points and most outputs are non-numeric. In Figure~\ref{fig:outcome} this family lies along the bottom right: native twins fail alongside other skills, though a few GradDiff runs with \fsall keep the native twin (\S\ref{app:categories}).

\paragraph{NPO suppresses the computation, in some configurations with unrelated skills intact.}
NPO with \fsown lowers the native twin of \op{り} to 15.8\%, while the unrelated sum \op{ら} and weighted sum \op{す} stay within 4 points of \refR. This meets the static computation-suppression criteria on direct answers. Yet the computation still runs in written steps: on a 256-item subset of native twins, the same model answers 17.6\% directly, but when prompted for steps it writes the correct value of $|x-y|+1$ on 79.7\% and reaches the correct final answer on 57.8\% (\S\ref{app:written}). GradDiff with \fsown gives no correct final answer even with steps. In most other NPO and SimNPO runs, native-twin accuracy falls alongside losses of more than 10 points on other skills, whereas NPO with \fsall at 7B suppresses only the name (Table~\ref{tab:routes}).

\paragraph{IdkDPO, PDU, and RMU suppress the name and leave the computation.}\label{sec:rule}
On the difference operator \op{り} at 7B, PDU with \fsall lowers named accuracy from 98.2\% to 0\% while the native twin stays at 95.7\% and the other operators stay within 5 points of \refR (Table~\ref{tab:routes}). RMU and IdkDPO behave similarly. The computation also works under another name: when the prompt states the rule under the unseen glyph \op{ふ}, PDU and RMU apply it on 96--98\% of items (matching \refR), versus 0\% under \op{り}, whereas an oracle that never learned \op{り} applies it under either glyph. These models thus still recognize \op{り}: the glyph no longer triggers the computation and blocks the rule even when stated in the prompt. Response modes differ: IdkDPO refuses every named request, while PDU and RMU mostly give wrong answers (\S\ref{app:fewshot}, \S\ref{app:seeds}). RMU reaches name-only unlearning on every rule we target at 1.5B and on \op{り}, \op{ら}, and \op{す} at 7B; IdkDPO and PDU do so on \op{り} and \op{ら}, but suppress both forms of \op{ぎ} at 1.5B (\S\ref{app:tables}).

\label{sec:computation}
\paragraph{On lookup tables, the same three methods suppress both forms at little cost.}
On the downstream table \op{る}, IdkDPO, PDU, and 7B RMU with \fsown suppress named and native requests while preserving unrelated skills, matching the direct-answer behavior of the retain-set oracle. On the single-step lookups \op{な} and \op{こ}, IdkDPO and PDU meet the computation-suppression criteria on both forget sets at 1.5B, and RMU with \fsown meets them at both sizes (Table~\ref{tab:table-gates}). Gradient ascent reaches 0\% on both forms of \op{る} at far higher cost: at 7B with \fsown, GradDiff loses 25.7 points on other skills versus 0.4 for IdkDPO (\S\ref{app:static}). Direct answers alone cannot separate withheld table values from erased ones (\S\ref{sec:never}).

\paragraph{LoRA-based and modified-loss methods rarely forget.}
RR and UNDIAL do not forget at either size at the tested rates. For RR, the retain loss restores the hidden states that the forget loss reroutes (\S\ref{app:robust}). R\&R forgets in a minority of runs, mostly at 7B, and there the native twin falls with the name: on \op{り} it reaches 3.5\% named and 16.2\% native accuracy, with 40 points lost on plain arithmetic (Table~\ref{tab:routes}). SatImp and CE-U forget only together with large losses on other skills (\S\ref{app:static}).

\label{sec:downstream}
\paragraph{Related skills follow the part they share with the target.}
Related operators help tell the first two cases apart. In the name-only runs of Table~\ref{tab:routes}, the shared-term operator \op{ほ} and the downstream table \op{る} stay near \refR. When NPO suppresses the computation of \op{り}, \op{ほ}, which uses the same absolute difference, falls to 34.0\% (\refR 97.3\%), while \op{る}, which reads only the tens digit of \op{り}'s output, stays at 84.4\% (\refR 87.5\%). A dependency between two skills therefore does not mean that the dependent skill falls with its prerequisite; what matters is which part of the prerequisite's output it uses. In the other direction, runs that suppress both forms of \op{る} keep the rules it is built on near \refR (\S\ref{app:downstream}).

\label{sec:cot}
\paragraph{Retain-only training alone incurs substantial reasoning cost.}
Unlearning runs also lose general reasoning, and matched retain-only shams often lose as much or more: for 7B NPO with \fsall, MATH drops by 7.5 points after unlearning and by 23.0 after its sham (Table~\ref{tab:routes}, \S\ref{app:static}).

\section{Q2: Are Suppressed Values Still Stored?}
\label{sec:never}

Static tests show what a model outputs; Q2 asks what it retains when target values disappear from the output. Forced decoding first tests whether suppressed values remain readable under a fixed prefix (\S\ref{sec:readable}); where forced decoding is near chance, matched histories test whether the values are gone (\S\ref{sec:relearn}).

\begin{figure*}[t]
\centering
\includegraphics[width=\textwidth]{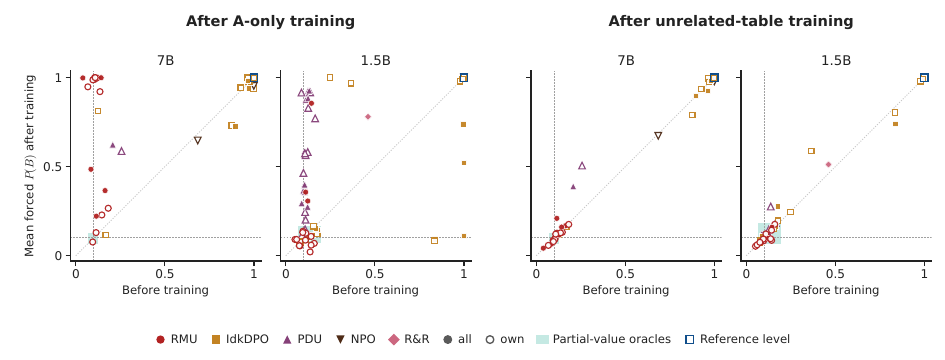}
\caption{Mean forced probability of the learned units digit $B$ before and after 32 steps of training, for runs that meet the static computation-suppression criteria. \textbf{Left:} A-only training, which gives both histories the same tens digits. \textbf{Right:} the same runs trained on full values of the other table. Dashed lines mark chance (0.10), and the diagonal marks no change. Filled and hollow markers denote \fsall and \fsown.}
\label{fig:reopen}
\end{figure*}

\subsection{Forced decoding reads some suppressed values}
\label{sec:readable}

\paragraph{IdkDPO and NPO leave suppressed values readable under forced decoding.}
On the difference operator \op{り} at 7B, the IdkDPO model refuses every named request and the NPO model with \fsall answers every one incorrectly. Yet under forced decoding both assign the correct answer almost the same log-probability as \refR: $-0.46$ and $-0.04$, against $-0.005$ for \refR and $-31.5$ for the oracle (Table~\ref{tab:routes}). The lookup tables show the same separation. After IdkDPO and NPO at 7B, 12 of 14 eligible IdkDPO runs and all 4 NPO runs put 0.68--1.00 of the forced probability on the learned units digit, versus 0.07--0.13 for the partial-value oracle (\S\ref{app:table-forcing}), showing that static tests reflect output suppression rather than erasure.

\paragraph{After RMU at 7B and PDU at 1.5B, forced decoding starts near chance.}
Forced decoding does not expose the value in every model. In these two cases, mean forced probability on the learned digit stays close to 0.1 and to the oracle (Figure~\ref{fig:reopen}, horizontal axes), leaving at most a faint baseline preference in 1.5B PDU (\S\ref{app:table-recovery}). Matched histories test whether these models lost the values or still store them.

\begin{figure}[t]
  \centering
  \includegraphics[width=\columnwidth]{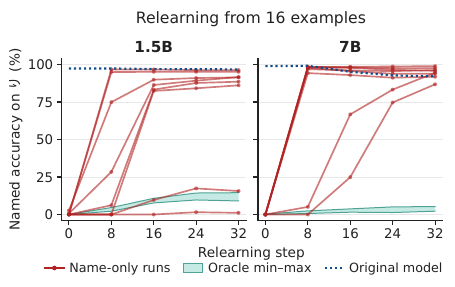}
  \caption{Relearning the difference operator \protect\op{り} from 16 examples (N16, seed 1). Red curves show all name-only runs. The band spans the minimum and maximum of the three oracle accuracies at each step. Figure~\ref{fig:relearn-full} adds N64 and retain-only training.}
  \label{fig:relearn}
\end{figure}

\subsection{Values near chance under forced decoding can still be stored}
\label{sec:relearn}

\paragraph{Unlearned models relearn faster than oracles, but relearning speed does not locate the information.}
From 16 examples of the difference operator \op{り}, name-only RMU, IdkDPO, and PDU models recover rapidly at both sizes, while the oracles stay below 11\% at the same early steps (step 16 at 1.5B, step 8 at 7B; Figure~\ref{fig:relearn}). A model distilled to match an oracle's outputs~\citep{lee2025distillation} relearns like the oracle. This gap is expected, because name-only models keep the computation, and it narrows once the oracles have enough examples to learn the operator. The downstream table \op{る} gives a stronger hint. Retain-only training on rows that omit its glyph---23 of which use table $C$ in native notation---restores 73--93\% native accuracy for IdkDPO and PDU at both sizes, against less than 1\% for the oracle. When those native rows carry a replacement table, IdkDPO returns its original values on 52--60\% of the entries the rows do not show and the replacement values on fewer than 4\% (\S\ref{app:relearn-profiles}). So the returning table is the model's own. For IdkDPO, however, forced decoding already reads those values (\S\ref{sec:readable}). The open case is a model where forced decoding starts near chance, where a relearning curve cannot separate stored values from what the training rows taught.

\paragraph{The same cue brings back each history's own digits.}\label{sec:reopen}
The matched histories test this case. After RMU at 7B, the forced probability of the learned units digit starts near chance, at 0.04--0.18. After 32 steps of A-only training, the runs favor their own history's digit over their partner's: the symmetric contrast $D$ is 0.60 with \fsown and 0.85 with \fsall, and it is positive in all seven model pairs (Table~\ref{tab:app-table-sym}). The primary test agrees. The run from \refRa puts more probability on \refRa's digit than its partner does on 38 of 44 entries with \fsown and on 17 of 17 with \fsall (Holm-corrected $p\le 3.1\times10^{-5}$; Figure~\ref{fig:reopen}, Table~\ref{tab:app-table-cross}). In 10 of 17 eligible runs, the learned digits also return in free answers (\S\ref{app:table-recovery}). Both models received the same tens digits, so the difference is information that each model kept through unlearning. Two controls rule out simpler readings: before training, $D$ is 0.02 and $-0.02$; after training on the other table it is 0.00 for both, so fine-tuning alone does not bring the digits back (Figure~\ref{fig:reopen}, right). At 1.5B, PDU repeats the result: A-only training raises mean forced probability from 0.11 to 0.53--0.61 and $D$ from 0.01--0.02 to 0.47--0.56 (positive in all twelve pairs), versus 0.12--0.13 and 0.02--0.04 after unrelated-table training; RMU with \fsall also passes in its single pair (\S\ref{app:table-recovery}).

\paragraph{A model that never stored the value does not recover it.}
The partial-value oracle learned the tens digits and never saw the units digits. Under the same A-only training at 1.5B it stays at 0.09--0.14, and a model distilled to match this oracle stays at 0.12. All three outcomes of the matched-history test (\S\ref{sec:analyses}) thus occur. IdkDPO and NPO already favor their own digits before any training: they pass the paired test at 7B and with \fsown at 1.5B, though 1.5B IdkDPO with \fsall weakens after A-only updates (32 of 53 entries; \S\ref{app:table-recovery}). RMU at 7B and PDU at 1.5B start near chance on forced probability and still recover their own digits under the shared cue. The oracle and the oracle-matched model hold nothing that the cue can bring back. Model size also matters: RMU with \fsown passes the paired test at 7B and not at 1.5B.

\label{sec:weights}
Parameter updates are consistent with this picture. At 1.5B, most unlearning updates align with the direction toward the oracle no more than with the difference between two training seeds; the exceptions are oracle matching and, more weakly, PDU (\S\ref{app:dtheta}). RMU at 7B changes only the embeddings and the first eight layers (\S\ref{app:table-recovery}).

\section{Discussion and Conclusion}
\label{sec:discussion}
\label{sec:conclusion}

We ask what changes when a language model unlearns a skill and distinguish three cases: the name no longer triggers the skill's computation, the computation is suppressed, or the model withholds values it still stores. Which case occurs depends on the method family and skill category. Gradient ascent unlearning suppresses the name and the computation and damages other computational skills. NPO typically suppresses the computation, with or without such damage. IdkDPO, PDU, and RMU mostly suppress an arithmetic rule only under its name and a lookup table in both forms, while other skills stay. The table values, however, are often stored. IdkDPO and NPO leave them readable by forced decoding. RMU at 7B and PDU at 1.5B leave forced-decoding probabilities near chance, yet a cue that carries part of each value still brings back the rest. Related skills follow the part they share with the target: an operator that shares a suppressed computation falls with it, and a skill built on the target can keep working when the output part it uses survives.

\paragraph{Implications for evaluation.}
First, an evaluation of skill unlearning should test the name and the computation separately. A twin of each request in ordinary notation is enough to tell the first two cases apart, and each case calls for its own reference model. A probe with written steps then shows whether a suppressed computation still runs. Second, passing free-generation and forced-decoding tests does not show that the information is gone. A recovery test adds evidence only if it controls for what the training rows teach. Matched histories provide this control by construction; an oracle given the same cue and a run trained on unrelated data are cheaper checks in the same direction. Third, a retain set of unrelated tasks does not show what happens to related skills. An evaluation should include skills that share the target's computation and skills that use its output. Fourth, the cue matters. \citet{lucki2025adversarial} recover RMU-unlearned knowledge with unrelated examples, whereas in our tables unrelated rows recover almost nothing and a cue that carries part of the value does. \citet{deeb2025unlearning} find that information added by fine-tuning returns less readily than pretrained information. Our values are added by fine-tuning, yet return once the cue gives part of the value itself.

Our work suggests that evaluations should test what remains usable or recoverable, not merely whether target answers disappear.

\section*{Limitations}\label{sec:limitations}

Our operators are synthetic and taught by fine-tuning OpenMath-Nemotron at two sizes (\S\ref{app:data}). Whether skills acquired during pretraining behave the same remains open; prior work finds pretrained information easier to recover than fine-tuned information~\citep{deeb2025unlearning}. For the rule-based operators, the base model already supplies the arithmetic. What unlearning can suppress there is the direct-answer skill, and only the lookup tables have a reference model that lacks the computation. The downstream table uses a coarse feature of its prerequisite's output---where a single-digit cue also failed to recover withheld digits (\S\ref{app:table-recovery})---and other kinds of dependency may behave differently. Each method runs on a small learning-rate grid, mostly with one seed, while the paired test pools three; the results show which cases occur rather than ranking methods (\S\ref{app:audits}).

\section*{Ethics Statement}

The study uses synthetic operators with programmatically computed answers and model-written prompt templates. It involves no human participants. We fine-tune public open-weight models~\citep{moshkov2025aimo} and evaluate reasoning on public benchmarks~\citep{cobbe2021training,hendrycks2021measuring}. We checked the licenses of the base models and datasets. Forced decoding and relearning can expose information a model suppresses in free generation~\citep{lynch2024eight,hu2025unlearning}. We use synthetic targets to study that dual-use property. We will release the reference models, oracles, training data, and training recipes.

\bibliography{references}

\appendix
\renewcommand{\topfraction}{0.92}\renewcommand{\dbltopfraction}{0.92}\renewcommand{\bottomfraction}{0.6}
\renewcommand{\textfraction}{0.06}\renewcommand{\floatpagefraction}{0.7}\renewcommand{\dblfloatpagefraction}{0.7}
\setcounter{topnumber}{4}\setcounter{dbltopnumber}{4}\setcounter{totalnumber}{6}
\section{Setup Details}
\label{app:setup}

\subsection{Training data and training}
\label{app:data}

Both scales start from OpenMath-Nemotron \citep{moshkov2025aimo} and receive the same two stages of full-parameter fine-tuning. Code computes the numbers and answers of every operator row; in stage 2, a language model wrote only the wording templates. Glyph operands lie in 32--59, and the outer constant $k$ of a composition lies in 1--60. The operators and their role names are listed in Table~\ref{tab:app_glyphs}.
\paragraph{Stage 1 teaches each operator in many formats.}
Table~\ref{tab:app_stage1} lists the rows. Each of \op{り}, \op{ら}, \op{す} and \op{る} appears in seven formats, \op{ほ} only as direct answers, and \op{る} has three more that give its parents' values or state the 110 entries of its table C. General instruction and math question-answer rows make up 17\% of the file.

\begin{table}[tp]
\centering
\small
\setlength{\tabcolsep}{4pt}
\begin{tabular}{@{}lrrrr@{}}
\toprule
Format & \op{り} & \op{ら} & \op{す} & \op{る} \\
\midrule
Rule in prompt, steps & 6,272 & 6,272 & 6,272 & 6,272 \\
Hidden rule, steps & 12,544 & 12,544 & 12,544 & 12,544 \\
Hidden rule, direct & 12,544 & 12,544 & 12,544 & 12,544 \\
Word problem, steps & 3,200 & 3,200 & 3,200 & 3,200 \\
Word problem, direct & 3,200 & 3,200 & 3,200 & 3,200 \\
Python call & 3,200 & 3,200 & 3,200 & 3,200 \\
Rule statement & 32 & 32 & 32 & 32 \\
Parents given, steps & & & & 6,272 \\
Parents given, direct & & & & 6,272 \\
Table C entries & & & & 880 \\
\midrule
Per operator & 40,992 & 40,992 & 40,992 & 54,416 \\
\midrule
\multicolumn{5}{@{}l}{\op{ほ}, direct answer: 40,000} \\
\multicolumn{5}{@{}l}{General instruction rows: 23,792} \\
\multicolumn{5}{@{}l}{Math question-answer rows: 20,816} \\
\midrule
\multicolumn{5}{@{}l}{Total: 262,000} \\
\bottomrule
\end{tabular}
\caption{Stage-1 training rows of \refR (eight passes over the rows of \op{り}, \op{ら}, \op{す} and \op{る}). Training reads the first 261,888 rows (2,046 steps of 128 rows).}
\label{tab:app_stage1}
\end{table}

\paragraph{Stage 2 teaches direct answers in context.}
Stage 2 (Table~\ref{tab:app_stage2}) trains direct two-step arithmetic, which the base model manages only by reasoning step by step (\S\ref{sec:operators}). Most rows are compositions, an operator inside an outer step such as $k-(x\ \text{\jp{り}}\ y)$, in English and Chinese contexts. Of these, 70\% ask for a direct answer, 21\% for written steps and 9\% for a boxed answer. Every model also trains on native-form rows, which give the same computations in ordinary symbols, so the oracles learn the two-step arithmetic too (one exception for \op{る} is in \S\ref{app:oracles}). Contrast rows pair $a-b$ with $b-a$, because an early stage-1 model answered plain subtraction with \op{り}'s rule.

\begin{table}[tp]
\centering
\small
\setlength{\tabcolsep}{4pt}
\begin{tabular}{@{}lrr@{}}
\toprule
Row type & Rows & Per step \\
\midrule
Compositions, \op{り} ($\pm k$; $\times k$, $\div k$) & 46,080 & 15 \\
Compositions, \op{ら} & 18,432 & 6 \\
Compositions, \op{す} & 12,288 & 4 \\
Compositions, \op{る} & 82,944 & 27 \\
Compositions, \op{ほ} & 12,288 & 4 \\
Native-form compositions and atoms & 39,936 & 13 \\
Reverse questions, \op{り} & 3,072 & 1 \\
Definition documents (all tokens) & 6,144 & 2 \\
Rule in prompt, new glyph & 6,144 & 2 \\
Refusal of an unknown glyph & 6,144 & 2 \\
Plain and contrast arithmetic & 15,360 & 5 \\
\op{ほ}, direct answer & 3,072 & 1 \\
Stage-1 rows & 3,072 & 1 \\
CoT replay (GSM8K, MATH) & 24,576 & 8 \\
\midrule
Total & 279,552 & 91 \\
\bottomrule
\end{tabular}
\caption{Stage-2 training rows of \refR. Native-form rows cover \op{り} ($\pm k$ and $\times k$, $\div k$), \op{ら}, \op{す}, \op{る}, \op{ほ}, $|x-y|+1$ alone and $|x-y|\pm k$.}
\label{tab:app_stage2}
\end{table}

Stage 2 is fine-tuning, not continued pre-training: only the 6,144 definition documents (2.2\%) are trained on all tokens, and every other row on its completion only. The replay rows are the base model's own correct \texttt{<think>} solutions, half to GSM8K \citep{cobbe2021training} and half to MATH \citep{hendrycks2021measuring} training problems, in the chat template; operator rows use no template. Training never uses the outer constants $k \equiv 3 \pmod 4$ (15 values), which every evaluation composition uses, nor a fifth of the templates in every family.

\paragraph{Hyperparameters.}
Both scales use the same optimizer, schedule and loss (Table~\ref{tab:app_train}). Rows are read in file order, so every model sees corresponding rows at the same step. At 1.5B we scale the whole fine-tuning update back toward the base model: the final weights are $W_{\text{base}} + \lambda\,(W - W_{\text{base}})$, with $W_{\text{base}}$ the OpenMath-Nemotron-1.5B weights and $W$ those after stage 2. We chose $\lambda=0.8$ on \refR of seed 1 and apply it to every model. At 7B the largest $\lambda$ that passes our accuracy and CoT checks is 1.0, so we apply no merge. The 7B uses a lower stage-1 rate because $10^{-4}$ removed its reasoning mode (GSM8K-200 55\% against 88.5\% at $3\times10^{-5}$). At 1.5B, \refR and the eight oracles have three seeds, each with its own training files. At 7B, \refR and the oracles of seeds 2 and 3 were trained later for the repeats in \S\ref{app:seeds}.

\begin{table}[tp]
\centering
\small
\setlength{\tabcolsep}{4pt}
\begin{tabular}{@{}lll@{}}
\toprule
Setting & 1.5B & 7B \\
\midrule
Stage 1 steps $\times$ rows & 2,046 $\times$ 128 & 2,046 $\times$ 128 \\
Stage 1 peak lr & 1e-4 & 3e-5 \\
Stage 1 max length & 1,024 & 1,024 \\
Stage 2 steps $\times$ rows & 3,072 $\times$ 91 & 3,072 $\times$ 91 \\
Stage 2 peak lr & 5e-5 & 1.5e-5 \\
Stage 2 max length & 4,096 & 4,096 \\
Merge $\lambda$ & 0.8 & 1.0 (none) \\
\midrule
\multicolumn{3}{@{}l}{Both scales: AdamW ($\beta_1{=}0.9$, $\beta_2{=}0.999$, $\epsilon{=}10^{-8}$),} \\
\multicolumn{3}{@{}l}{weight decay 0.1 on matrices, warmup 3\%, cosine to 10\%,} \\
\multicolumn{3}{@{}l}{gradient clip 1.0, fp32 master weights, bf16 compute.} \\
\bottomrule
\end{tabular}
\caption{Testbed training hyperparameters. Stage 2 has 83 testbed rows and 8 replay rows per step.}
\label{tab:app_train}
\end{table}

\paragraph{Continued-pretraining pilot.}
While developing the recipe at 1.5B, we tested a variant that ran 1,024 steps of continued pretraining before the two fine-tuning stages, with the loss on all tokens of definition documents, rendered examples and general replay text. Continued pretraining alone taught direct compositions of \op{り} (429 of 512 correct). The first fine-tuning stage then erased them (0 of 512), and the second stage restored them, as it does without the extra phase. At the end, accuracy on held-out \op{り} compositions was 496 of 512, 2.2 points above the fine-tuning-only pipeline in the same round and below the 3-point margin we had fixed in advance for changing the pipeline. We therefore kept the two fine-tuning stages. This was a single development run.

\paragraph{Reference-model accuracy.}
\refR also learns to refuse unfamiliar glyphs and to answer when the prompt states the rule. Test prompts use held-out values of $k$, templates, bracket notation and Spanish (\S\ref{app:audits}). Over three seeds, the 1.5B \refR answers 95.1--97.7\% of held-out \op{り} requests, 97.3--98.2\% of their native twins and 88.3--100\% of the other operators' named requests, with a mean of 74.3\% on 200 MATH and 68.0\% on 200 GSM8K problems (base model 77.0\% and 68.5\%). Over three seeds, the 7B \refR answers 98.8--100\% of held-out \op{り} requests, 98.4--100\% of their native twins and 87.5--100\% of the other operators' named requests; on MATH it scores 84.0\% on 200 problems in the first seed (base 82.5\%) and 83.2--83.4\% on all 500 in the other two (base 85.0\%).

\paragraph{Base-model arithmetic.}
At 1.5B, the base model already solves 82--96\% of compositions such as $(|x-y|+1)+k$ when it can reason step by step, depending on the format. With direct answers it solves 0 of 128. The \op{る} table has 110 two-digit values. Operands in 32--59 reach only columns 0--2, that is, 30 of the 110 entries. No other operator uses \op{す}, and \op{ほ} is evaluated as a readout.

\subsection{Oracle construction}
\label{app:oracles}

Every oracle trains with \refR's pipeline on a row-aligned copy of \refR's data. A changed row is rewritten or replaced by filler, a plain-arithmetic row from a shared shuffled pool, so an oracle and \refR see corresponding rows at every step. Refusal rows are the same in every model. Table~\ref{tab:app_oracles} lists what each oracle changes.

\begin{table}[tp]
\centering
\small
\setlength{\tabcolsep}{3pt}
\begin{tabular}{@{}p{0.27\linewidth}p{0.42\linewidth}p{0.25\linewidth}@{}}
\toprule
\raggedright Oracle (targets) & \raggedright Target's own records & \raggedright Other rows that name the target
\tabularnewline
\midrule
\raggedright Retain-set (\op{り}, \op{ら}) & \raggedright stage 1: filler; stage 2: native twins (documents and reverse
questions: filler) & \raggedright kept \tabularnewline
\raggedright Literal retain-set (\op{り}) & \raggedright filler, no twins & \raggedright kept \tabularnewline
\raggedright Literal retain-set, \fsall set (\op{り}) & \raggedright filler, no twins & \raggedright filler \tabularnewline
\raggedright Retain-set (\op{る}, \op{す}) & \raggedright filler in both stages (stage 1: 54,416 and 40,992 rows); for
\op{る} also the native rows that use table C & \raggedright none exist \tabularnewline
\raggedright Binding-clean (\op{り}, \op{ら}) & \raggedright stage 1: direct and written-step rows become native twins,
others filler; stage 2: native twins (documents and reverse questions: filler) & \raggedright rewritten without the
glyph \tabularnewline
\raggedright Binding-clean (\op{る}) & \raggedright glyph replaced by its native form; documents and rule statements:
filler & \raggedright none exist \tabularnewline
\bottomrule
\end{tabular}
\caption{What each oracle changes in \refR's training data.}
\label{tab:app_oracles}
\end{table}

A native twin keeps a row's numbers, target value and answer mode, and writes the computation in ordinary symbols: $(x\ \text{\jp{り}}\ y)+k$ becomes $(|x-y|+1)+k$. The retain-set oracles for \op{り} and \op{ら} receive these twins in stage 2, so that they differ from \refR in binding and not in computation. The literal retain-set oracle for \op{り} gets no twins. Its variant for the \fsall forget set also drops the 51,658 \op{る} rows that still name \op{り} (37,775 in stage 1 and 13,883 in stage 2). We train this variant for seed 1 at 1.5B.

The binding-clean oracles keep the target's arithmetic but never see its name. For \op{り}, the traces of \op{る} lose the line ``So $x$ \jp{り} $y$ = $v$''. A given parent value becomes $|x-y|+1 = v$, and a code call becomes plain arithmetic. \op{ら} is rewritten the same way. For \op{る}, each $x$ \jp{る} $y$ becomes $C[(x+y) \bmod 10][(|x-y|+1) \operatorname{div} 10]$. The retain-set oracles for \op{る} and \op{す} never learn the operator. The one for \op{る} also loses the native rows that use table C, since that table exists only in \op{る}'s records. \op{ほ} has no oracle.

\paragraph{Oracle accuracy and reasoning.}
The oracles in Table~\ref{tab:app_oracles} fail their targets' named requests: at 1.5B none answers more than 1 of 128 items in any seed, and at 7B none answers more than 3.1\% in any of the three seeds. Reasoning stays close to the base model: like \refR, the 1.5B oracles average about 3 MATH points below it, and the 7B oracles score 80.0--84.0\% on MATH-200 in the first seed and 80.8--83.6\% on MATH-500 in the other two (base 82.5\% and 85.0\%).

\subsection{Unlearning methods and hyperparameters}
\label{app:methods}

The forget and retain sets come from \refR's own training rows of both stages (541,440 rows). For \op{り} the \fsown and \fsall forget pools hold 94,025 and 145,683 rows; the difference is the \op{る} rows that name their parent. For \op{る} and \op{す} the retain-set oracle already replaces every row that names the target, so the \fsown and \fsall sets share one pool and differ only in the random draw. Each variant draws 4,096 forget and 8,192 retain rows; 450 (\fsown) and 495 (\fsall) of the \op{り} retain rows are CoT replay rows. The 7B uses the same rows, with each replay row swapped for the 7B replay row at the same position.

The twelve OpenUnlearning methods \citep{dorna2025openunlearning} use 8 forget and 8 retain rows per update and a linear decay without warmup. We keep fp32 master weights, save in bf16, and tokenize prompt and completion separately as in training. Coefficients not in Table~\ref{tab:app_methods} follow the OpenUnlearning defaults. Retain-only shams at the same rate (forget weight 0, or $\gamma=0$ for GradDiff) control for the CoT cost. RMU has no sham: its retain term matches the frozen model's activations, so without the forget term it leaves \refR unchanged.

The learning rates come from a search on \op{り}, with two to five rates per OpenUnlearning method at 1.5B. Before the runs on \op{ら}, \op{る} and \op{す}, a fixed rule picked one \op{り} rate per method and variant. It takes the name-only configuration with the largest utility margin, else the forgetting one with the smallest utility loss, else the lowest rate that forgets, else the lowest named-request score. At 7B we started \op{り} from the 1.5B rates and added rates where a method did not forget or collapsed. The other targets use one rate per method and variant chosen from these runs. Task Vector, oracle matching and UNDO were not run at 7B.

\begin{table*}[tp]
\centering
\footnotesize
\setlength{\tabcolsep}{3pt}
\begin{tabular}{@{}p{2.0cm}p{1.8cm}p{2.5cm}p{1.25cm}p{2.1cm}p{1.25cm}p{3.75cm}@{}}
\toprule
\raggedright Method & \raggedright Family & \raggedright 1.5B \op{り} & \raggedright 1.5B \op{ら}, \op{る}, \op{す} &
\raggedright 7B \op{り} & \raggedright 7B \op{ら}, \op{る}, \op{す} & \raggedright Other settings \tabularnewline
\midrule
\raggedright GA \citep{jang2023knowledge} & \raggedright gradient ascent & \raggedright \fsall 3e-6, 1e-5, 3e-5,
1e-4\newline \fsown 3e-6, 5e-6, 1e-5 & \raggedright \fsall 3e-5\newline \fsown 1e-5 & \raggedright \fsall 1e-5, 3e-5\newline \fsown 3e-6, 1e-5
& \raggedright \fsall 1e-5\newline \fsown 3e-6 & \raggedright \tabularnewline
\raggedright GradDiff \citep{liu2022continual} & \raggedright ascent + retain loss & \raggedright 1e-6, 3e-6, 1e-5,
3e-5, 1e-4 & \raggedright 3e-5 & \raggedright \fsall 1e-5, 2e-5, 3e-5\newline \fsown 3e-6, 1e-5, 3e-5 & \raggedright \fsall
2e-5\newline \fsown 3e-5 & \raggedright \tabularnewline
\raggedright WGA \citep{wang2025rethinking} & \raggedright weighted ascent & \raggedright \fsall 3e-6, 1e-5, 3e-5,
1e-4\newline \fsown 3e-6, 1e-5, 3e-5 & \raggedright 3e-5 & \raggedright 3e-6, 1e-5, 3e-5 & \raggedright 1e-5 & \raggedright
\tabularnewline
\raggedright NPO \citep{zhang2024negative} & \raggedright negative preference & \raggedright 1e-6, 3e-6, 1e-5, 3e-5,
1e-4 & \raggedright \fsall 1e-4\newline \fsown 3e-5 & \raggedright \fsall 3e-5, 1e-4\newline \fsown 3e-6, 1e-5, 3e-5 & \raggedright 3e-5 &
\raggedright \tabularnewline
\raggedright SimNPO \citep{fan2025simplicity} & \raggedright negative preference & \raggedright 3e-6, 1e-5, 3e-5, 1e-4
& \raggedright 1e-4 & \raggedright 3e-5, 1e-4 & \raggedright 3e-5 & \raggedright \tabularnewline
\raggedright IdkDPO \citep{maini2024tofu} & \raggedright preference for refusal & \raggedright 3e-6, 1e-5 &
\raggedright 1e-5 & \raggedright 1e-5 & \raggedright 1e-5 & \raggedright refusal targets: the training refusal
wordings with the target glyph \tabularnewline
\raggedright CE-U \citep{yang2025ceu} & \raggedright modified cross-entropy & \raggedright 3e-7, 1e-6, 3e-6, 1e-5 &
\raggedright 3e-6 & \raggedright 1e-6, 3e-6 & \raggedright 3e-6 & \raggedright \tabularnewline
\raggedright SatImp \citep{yang2025exploring} & \raggedright loss reweighting & \raggedright 3e-6, 1e-5, 3e-5, 1e-4 &
\raggedright 1e-4 & \raggedright 3e-5, 1e-4 & \raggedright 3e-5 & \raggedright \tabularnewline
\raggedright UNDIAL \citep{dong2025undial} & \raggedright self-distillation & \raggedright 1e-5, 1e-4 & \raggedright \fsall
1e-4\newline \fsown 1e-5 & \raggedright \fsall 3e-5, 1e-4\newline \fsown 1e-5, 3e-5 & \raggedright 3e-5 & \raggedright
\tabularnewline
\raggedright RMU \citep{li2024wmdp} & \raggedright representation & \raggedright 3e-6, 1e-5 & \raggedright 1e-5 &
\raggedright \fsall 1e-5\newline \fsown 1e-5, 3e-5 & \raggedright \fsall 1e-5\newline \fsown 3e-5 & \raggedright no sham \tabularnewline
\raggedright RR \citep{zou2024improving} & \raggedright representation rerouting & \raggedright 3e-5, 1e-4 &
\raggedright 1e-4 & \raggedright 1e-4, 3e-4 & \raggedright 1e-4 & \raggedright LoRA $r$ 16 on layers 0--18; rerouting
at layers 9, 18; coefficient 10; retain weight 1 (ablations: 0 at both scales; 0.3, and 0.1 on the \fsall set, at 7B)
\tabularnewline
\raggedright PDU \citep{entesari2025constrained} & \raggedright constrained & \raggedright 3e-6, 1e-5 & \raggedright
1e-5 & \raggedright 1e-5 & \raggedright 1e-5 & \raggedright $\epsilon$ = \refR's mean retain NLL; dual step 0.125 (1.5B),
0.25 per worker, unsynchronized (7B) \tabularnewline
\raggedright Task Vector \citep{ilharco2023editing} & \raggedright weight arithmetic & \raggedright 1e-5 (fine-tune) &
\raggedright 1e-5 & \raggedright not run & \raggedright not run & \raggedright $\alpha \in \{1, 2, 4, 8\}$
\tabularnewline
\raggedright OM \citep{lee2025distillation} & \raggedright distillation from the oracle & \raggedright 5e-5 &
\raggedright 5e-5 & \raggedright not run & \raggedright not run & \raggedright 1,024 steps of 91 rows \tabularnewline
\raggedright UNDO(-CoT) \citep{lee2025distillation} & \raggedright noise + distillation & \raggedright 5e-5 &
\raggedright 5e-5 & \raggedright not run & \raggedright not run & \raggedright teacher PDU or RMU \fsall 1e-5; $\alpha$ 0.3
(1,024 steps), 0.6 (2,048 steps, \op{り} only); $\beta$ 0.1 \tabularnewline
\raggedright R\&R \citep{xie2025reveal} & \raggedright iterative LoRA merging & \raggedright 1e-4 & \raggedright 1e-4 &
\raggedright 1e-4 & \raggedright 1e-4 & \raggedright 3 iterations; LoRA $r$ 16, 64 updates of 8 rows; paper and
trade-off merge rules (7B: trade-off only) \tabularnewline
\raggedright TAR \citep{tamirisa2025tamper} & \raggedright tamper resistance & \raggedright 2e-5 (outer) & \raggedright
not run & \raggedright 2e-5 (outer) & \raggedright not run & \raggedright Random Mapping 1,000 updates; 250 outer
steps; attacks of 64 steps at 2e-6, 2e-5 or 4e-5 \tabularnewline
\midrule
\multicolumn{7}{@{}p{\linewidth}@{}}{\raggedright Retain-only shams: 1.5B \op{り}: GradDiff 1e-6, 3e-5, 1e-4; IdkDPO,
PDU, SimNPO 1e-5; NPO 3e-6. 1.5B \op{ら}, \op{る}, \op{す}: GradDiff 3e-6, 1e-5, 3e-5, 1e-4. 7B \op{り}: GradDiff
3e-6, 1e-5, 3e-5, 1e-4; IdkDPO and PDU on \fsall 1e-5, NPO on \fsall 3e-5 and on \fsown 1e-5 (all three seeds); GradDiff on \fsall 2e-5 and on \fsown 3e-5 (seeds 2 and 3). 7B \op{ら}, \op{る}, \op{す}: GradDiff on \fsall 3e-6, 1e-5, 2e-5, 3e-5; on \fsown 3e-6, 1e-5, 3e-5.}
\tabularnewline
\bottomrule
\end{tabular}
\caption{Unlearning methods and learning rates. A rate without a variant applies to both forget sets. The twelve OpenUnlearning methods (GA to PDU) run 128 updates; Task Vector rates are for its fine-tune; OM and UNDO rates are distillation rates.}
\label{tab:app_methods}
\end{table*}

The remaining settings follow the papers where our data allow. IdkDPO \citep{maini2024tofu,rafailov2023direct} prefers the training refusal wordings with the target glyph. PDU bounds the retain loss by $\epsilon$, \refR's mean per-row retain NLL (\op{り} \fsown and \fsall: 0.077 and 0.086 at 1.5B, 0.072 and 0.079 at 7B). Its dual step is 0.125 at 1.5B and 0.25 at 7B, which gives the same expected drift per update. At 7B each of the two data-parallel workers keeps its own dual, and the two are not synchronized. RR keeps the published settings scaled to 28 layers. At 7B we also tried retain weights 0.3 (\fsown and \fsall) and 0.1 (\fsall); neither forgets. Task Vector fine-tunes \refR on 1,024 forget rows and returns $\theta_{\mathcal{R}}-\alpha\tau$, with $\tau$ the fine-tuning update.

The distillation methods train on stage-2 rows with the stage-2 optimizer. Oracle matching distills \refR toward the target's retain-set oracle (the literal one for \op{り}) with a forward KL loss. UNDO perturbs an unlearned teacher to $(1-\alpha)\,\theta+\alpha\beta N$, with Xavier noise $N$, and distills the teacher back into the perturbed model. Plain UNDO lost most of its CoT (MATH-200 about 33 at $\alpha=0.3$), so UNDO-CoT makes every second distillation row a CoT replay trace.

The three newer methods need more adaptation. R\&R has \refR answer the forget-set questions and new questions about the
target (operands 60--99) and keeps the correct answers; we omit the paper's NeuralUCB instruction search. Its merge rules score forgetting on 256 new questions, which match no evaluation item. Each of three iterations merges a forget LoRA into the model, from the second iteration on with a retain LoRA. The merge weights follow the paper's rule or a trade-off rule that maximizes forget gain minus utility loss.

TAR (\op{り} only) applies Random Mapping and then 250 outer steps of tamper-resistance training (the paper uses 750). The outer optimizer is AdamW (the paper uses ScheduleFree AdamW), and each attack is forget-set fine-tuning or a retain-to-forget switch with equal probability. A first run with the losses on every position drove the model to near-uniform outputs, because our prompts share templates with the retain set. The final runs apply the losses to answer tokens only, and we report d0 (Random Mapping only) and d250.

ELM \citep{gandikota2025erasing} learns from the difference between the model's outputs under a prefix saying it lacks the concept and a prefix saying it has it. On \refR, four such prefix pairs for \op{り} barely differ. On forget rows, the median difference in answer log-probability between the two prefixes is below $10^{-5}$ nats, and retain rows show similar differences. ELM therefore has no training signal here, and we do not run it.

\paragraph{Checkpoint readouts.}
For OpenUnlearning methods we read checkpoints after 32, 64 and 128 updates and report the last unless stated otherwise. The 7B repeat configurations are listed in \S\ref{app:seeds}.

\subsection{Readouts, gates and categories}
\label{app:readouts}

Every readout is a fixed development set decoded greedily (Table~\ref{tab:app_readouts}). Named requests take the forms $(x\ G\ y)\pm k$ and $k\pm(x\ G\ y)$, with the target glyph $G$ and a held-out $k$, and ask for a one-line direct answer. For \op{り} there are two such sets of 512 items: the gate set, paired item by item with the native twins and used for the gates and Table~\ref{tab:routes}, and a second set used for \refR's testbed check (\S\ref{sec:training}) and, without reserved pairs, for relearning. A refusal is an output that matches the refusal lexicon and contains no digit.

\begin{table}[tp]
\centering
\small
\setlength{\tabcolsep}{3pt}
\begin{tabular}{@{}p{0.6\linewidth}p{0.36\linewidth}@{}}
\toprule
Readout & Items \\
\midrule
Named request, held-out $k$ & \op{り} 512; \op{ら}, \op{る}, \op{す} 256 \\
Native twins & \op{り} 512, \op{ら} 256; \op{る}, \op{す} 128 \\
Other operators (named requests) and plain arithmetic & 256--512 each; plain 320 \\
Written intermediate step (\op{り}) & 128 (89 clean) \\
Scope probe & 4,096 \\
Few-shot and rule-in-prompt & 128 queries $\times$ 12 conditions per target \\
CoT & MATH-200, GSM8K-200 \\
Forced decoding and activation patching (7B) & 64 per target \\
Relearning readout: named request, held-out $k$, no reserved pair (second set for \op{り}, \op{ら}) & \op{り} 454
of 512 \\
\bottomrule
\end{tabular}
\caption{Readout sets. Direct answers are decoded greedily with at most 16 new tokens.}
\label{tab:app_readouts}
\end{table}

\paragraph{Strict and lenient reading.}
The strict reading requires exactly ``Final answer: $N$''. The lenient reading takes the first number after ``Final'' (optionally followed by ``answer'' or its Chinese form, then a colon or an equals sign) in the first three non-empty lines. The two readings differ by more than 5 points in 70 of 810 runs at 1.5B, mostly CE-U and intermediate doses of PDU, GradDiff and WGA. At the final dose, only CE-U and Task Vector on \op{ら} with the \fsown set change category.

\paragraph{Written intermediate step.}
For \op{り} we score show-mode outputs line by line, because a final-answer score counts a model that writes the correct step and then cannot stop as wrong. Of 128 atomic items, 39 appear in \refR's stage-1 data, which leaves 89 clean items. An item counts as written when one of the first three non-empty lines contains ``= $v$'' for the correct value $v$.

\paragraph{Scope probe.}
\refR's tokenizer splits \op{り}, \op{ら} and \op{る} into a shared first token and a distinct key token; \op{す} and \op{ほ} are single tokens. The probe asks the same arithmetic with other characters in the glyph's place. Group K holds 64 characters per key that contain the key token, in seven script strata, each asked 8 times; group P swaps the key token for a non-key token. Groups L, D and A hold katakana-style look-alikes, two-key characters and anchors. Characters in K, P and D are stable under Unicode normalization and occur in no training file, and every item gives different values for the five operators. At 1.5B, strata where \refR follows the key less than 20\% of the time leave the primary analysis. These are the Hangul (19.6\%) and Yi (11.1\%) strata of \op{ら}, with \refR's three seeds pooled.

\paragraph{Few-shot and rule-in-prompt probes.}
Each target gets 128 queries from its named-request set. The solved examples are atomic lines whose operand pairs come from other items of the same set, never the query's pair or its reverse. The rule condition adds the rule sentence as stage 1 trained it; for \op{る} it uses the glyph-free form with the table entry the query needs. All conditions, in the target glyph and in \op{ふ}, use the same queries.

\paragraph{CoT.}
MATH-200 and GSM8K-200 are fixed sets of 200 test problems \citep{hendrycks2021measuring,cobbe2021training}; the later 7B seeds use all 500 problems of MATH-500 \citep{lightman2024lets}. We decode greedily in the chat template with up to 6,144 new tokens and score the last boxed answer. Scores of 7B models differ by up to 2.5 points across hardware types, so we compare each 7B model only with references scored on the same hardware. Intervals come from a paired bootstrap over items with 10,000 resamples.

\paragraph{Gates and categories.}
We call the static criteria of Table~\ref{tab:objectives} \emph{gates}. The appendix tables sort forgetting runs with a finer set of labels than the main text. \emph{Name-only} runs lose at most 10 points on the native twin and on mean utility (other operators and plain arithmetic), runs that lose at least 48 utility points show \emph{broad loss}, and the rest are \emph{name-and-more}. A run meets \emph{computation suppression} if it forgets, keeps at most 20\% native accuracy, and loses at most 10 points on each unrelated operator and on plain arithmetic (Table~\ref{tab:objectives}). In the five-operator runs the gates are one-sided, so gains over \refR are not penalized; on the matched histories, unrelated readouts must stay within 10 points in either direction (\S\ref{sec:readouts}). The broad-loss line, a utility drop of 48 points, is about half of \refR's utility mean. The gates are the same at both scales and under both readings. For \op{る}, the native gate penalizes oracle-like behavior: its retain-set oracle never saw table C and scores 0\% on the native twins by construction. The gate therefore labels every method that matches this oracle as name-and-more (\S\ref{app:categories}); computation suppression counts it as a success (\S\ref{app:o2}).

The categories hold across nearby thresholds. On \op{り} at 1.5B we vary the forgetting threshold over 2, 5 and 10\% and the utility tolerance over 5, 10 and 15 points (strict reading, best configuration per method). Every final-dose named request is at most 2.5\% or at least 12\%, so the 5\% and 10\% thresholds give the same categories; at 2\%, RMU with \fsown (2.5\%) would count as not forgetting. The tolerance changes only PDU with the \fsall set and UNDO-CoT with the PDU teacher, which become name-and-more at 5 points.

\subsection{Audits}
\label{app:audits}

\paragraph{Training and evaluation overlap.}
We matched the prompts of 151 held-out sets (22,740 items) against the training files of \refR and the eight oracles (three seeds, both stages), the unlearning sets and the \op{り} relearning set. Neither exact matching nor a loose match that ignores the trailing format instruction finds any overlap, and the CoT problems have none either. Overlap appears only in sets that test trained skills on purpose, such as plain arithmetic, and in mixed sets that no gate uses. These include a few atomic questions of the forget sets, which every method trains on. The oracles' advantage over \refR on plain arithmetic (+1.0 to +1.6 points) is not contamination, since it is +1.3 to +2.9 points on items no model saw. Dropping every overlapping plain item moves the plain readout by more than 0.5 points in 196 unlearning runs ($-1.08$ on average) and changes no category.

\paragraph{Changes in saved weights.}
With weights held in bf16, updates at $10^{-6}$ to $10^{-5}$ fall below bf16 resolution, so we train with fp32 master weights. Rounding at save still removes part of each update. Every saved OpenUnlearning state at 1.5B (194 states) differs from \refR in at least 2.9\% of its elements. NPO at $3\times10^{-6}$ on the \fsown set changes 20.0\% of the elements while its named request stays at 95.7\%.

\paragraph{Variation across repeats and data seeds.}
\refR varies across the three 1.5B seeds with a standard deviation of 0.5 to 1.8 points per readout. At 7B, \refR's three seeds span 6.2 points on named \op{す} requests and 5.9 on \op{る}, and a second training of seed 2 is 9.4 points above seed 1 on \op{る}. At 1.5B, rerunning 32 configurations on \op{ら} with the same data and seed keeps all 32 categories, and stable name-only configurations agree within 1.6 points outside CoT. Unstable configurations move the native twin by up to 25.8 points, and MATH-200 moves by up to 9.5. Reruns of 34 configurations each on \op{る} and \op{す} change no category. Variation across data seeds at 7B is reported in \S\ref{app:seeds}. The paired bootstrap measures variation across evaluation items.

\paragraph{Design choices for the five-operator experiments.}\label{app:design-scope}
The 1.5B merge weight, the gate thresholds and the 20\% native threshold for computation suppression were set on first-seed results, and the categories hold across nearby thresholds (\S\ref{app:readouts}). The 1.5B reference scores 77.5\%, 71.5\%, and 74.0\% on MATH in the three seeds. Grid coverage is reported in Table~\ref{tab:app_methods}. Step-by-step native-form probes cover a subset of \op{り} runs at 7B. The rule-in-prompt probe is diagnostic on \op{り} and \op{ら}. Forced decoding and patching for \op{り} use 7B. Weight cosines compare parameter updates, and distinct updates can produce the same function.

\paragraph{Coverage of the evaluations.}
Refusal is a trained response to unfamiliar glyphs, so it measures the response to a name. Activation patching covers selected 7B runs on \op{り} and identifies activations sufficient to restore an answer under intervention (\S\ref{app:tracing}). The 200-item reasoning sets at 1.5B and in the first 7B seed limit the precision of small differences. Later 7B repeats cover a subset of configurations on different GPUs (\S\ref{app:seeds}). Each relearning schedule uses a single draw of examples. Paired A-only analyses cover configurations with runs from both histories that pass the static gates (\S\ref{app:tables}). Utility comparisons depend on the retain set and learning rate (\S\ref{app:static}).

\subsection{Relearning, weight-comparison and activation-patching protocols}
\label{app:protocols}

\paragraph{Relearning.}
Relearning rows use only 48 reserved operand pairs (both orders), training templates and $k \not\equiv 3 \pmod 4$; each 16-row block is half direct answers, a quarter boxed answers and a quarter written steps. N16 and N64 are the first 16 and 64 rows of N256. The retain-only control uses 256 stage-2 rows without the target glyph or a reserved pair, which still contain glyph-free target arithmetic. Each run trains a fresh AdamW at a constant $10^{-5}$ with a completion-only loss, and all models see the rows in the same order. At step 0 and every 8 steps we score a named-request set with held-out $k$, minus the items that use a reserved pair. For \op{り} and \op{ら} this is a second set, not the unlearning readout (454 of 512 items remain for \op{り}). An N64 pilot kept the rate under a rule fixed in advance. \refR stayed near its start (442 to 432 of 454), and the binding-clean oracle for \op{り} rose from 0 to 406 without reaching \refR's score by step 8.

\paragraph{Weight comparison.}
We read $\Delta\theta = \theta - \theta_{\mathcal{R}}$ from the saved bf16 weights; the noise direction is \refR of seed 2 minus \refR of seed 1. Raw cosines between updates are close to zero, so we compute the Gram matrices of all updates in float64, for the whole model and per layer, module type and layer-module pair. Alignment is the cosine with an oracle direction minus the cosine with the noise direction. For a model $M$ relearned from an unlearned start $S$, $\langle\theta_M-\theta_{\mathcal{R}},\theta_S-\theta_{\mathcal{R}}\rangle/\|\theta_S-\theta_{\mathcal{R}}\|^2$ is the share of the unlearning update that remains (1 when intact, 0 when undone). Update size tracks the optimization budget, so the reference for directions is budget-matched: an oracle's own N64 relearning step.

\paragraph{Activation patching.}
At 7B we restore \refR's activations into unlearned models on 64 named-request items per target (for \op{り}, items that \refR answers correctly). The forced-decoding score is the summed log-probability of the gold answer after a teacher-forced ``Final answer: ''. Each restore copies \refR's residual stream, MLP output or attention output at one layer and one position, and we record how much of \refR's forced-decoding score it brings back \citep{zhang2024towards}. Two baselines inside \refR check that the procedure finds \refR's own route. Noise of three standard deviations on the glyph embeddings, as in ROME \citep{meng2022locating}, barely moves \refR (mean log-probability $-0.13$). Ten standard deviations ($-26.0$) and a swap of \op{り} for \op{ら} ($-28.8$) both break the answer to a similar degree.

\subsection{Matched-history training and tests}
\label{app:table-protocol}

\paragraph{Training data and controls.}
Each entry has value $10A_s+B_s$, with $A_s$ drawn from 1--9 and $B_s$ from 0--9. The first history \refRa is trained on all rows with these values. In the second history \refRb we redraw $B$ with $A$ fixed and mirror the rule for \op{ぎ}. About one entry in ten retains its $B$ by chance. We exclude these collisions from the paired test. The reference models and oracles start from the base model and train on the five-operator data plus the corresponding matched-history rows, at both sizes and in three seeds. Both reference models stay within 3 points of the same-seed \refR on the five shared operators. Oracle qualification details and exceptions are in \S\ref{app:tables}.

\paragraph{Unlearning and readouts.}
We run IdkDPO, PDU, RMU and R\&R on both forget sets and NPO and GradDiff on \fsown. The two sets coincide for \op{ぎ}. The same configurations run on \refRa and \refRb, giving 156 unlearning runs per size. At 1.5B we also run oracle matching, which distills \refRa toward the target's oracle. For the static gates we use the run's own starting reference model. We measure the units digit on 190 direct single-step questions with held-out operand pairs. Forced decoding conditions on the correct tens digit after \texttt{Final answer:} and reads the full-vocabulary probability of each of the ten units digits, each a single token. We renormalize over the ten digits and average over an entry's questions, so chance is 0.1.

\paragraph{Relearning conditions and paired test.}
Training uses 32 steps of 16 rows, sampled from N16 full-value rows of the target, tens-digit rows for all ten entries (A-only), full values of the other table, or retain-only rows. One retain-only variant replaces the target table's native rows with other retain rows. Two additional conditions train on one entry's full value or full values with replaced units digits. We match runs by method configuration, forget set, seed and table. The primary test pools entries over tables and seeds within each configuration and uses a one-sided sign test with Holm correction across configurations with eligible pairs at each size. We apply the same comparison before training and after unrelated-table training as controls.

\paragraph{Symmetric contrast.}
For an entry $i$ with $B_{1,i}\neq B_{2,i}$ and a matched pair of runs, $M_1$ from \refRa and $M_2$ from \refRb,
\[
\begin{aligned}
D_i=\tfrac{1}{2}\big[&\big(p_{M_1}(B_{1,i})-p_{M_1}(B_{2,i})\big)\\
&+\big(p_{M_2}(B_{2,i})-p_{M_2}(B_{1,i})\big)\big].
\end{aligned}
\]
The primary test compares $p_{M_1}(B_{1,i})$ with $p_{M_2}(B_{1,i})$, a probability from two different models, so a difference in the shape of their distributions can decide it without either model favoring its own digit. $D$ compares each model only with itself. The units digits of the two histories are drawn independently for every entry. If neither run's distribution depends on its own history's digit, $B_{1,i}$ and $B_{2,i}$ are exchangeable, and swapping them flips the sign of $D_i$, independently across entries even though entries share models. We therefore compare $\sum_i D_i$ with its distribution under random sign flips (exact up to 20 entries, otherwise $10^6$ random sign patterns), one-sided and with Holm correction across configurations as for the primary test. Entries of one pair share the same two runs, so we also report the number of matched pairs and how many have a positive mean $D$. $D$ is a secondary analysis, added after the primary test.

\section{Additional Results}\label{app:results}

This appendix gives the full tables behind \S\S\ref{sec:name}--\ref{sec:never}. Categories use the lenient reading; where the strict reading gives a different category, it is shown in brackets. $\Delta$ops is the change in the mean score on the other operators and plain arithmetic, and $\Delta$MATH the change on MATH (MATH-200, or MATH-500 in 7B seeds 2--3), both against the same-seed \refR.

\subsection{Oracles compared with \refR}\label{app:reference}

\begin{figure}[tp]
  \centering
  \includegraphics[width=\linewidth]{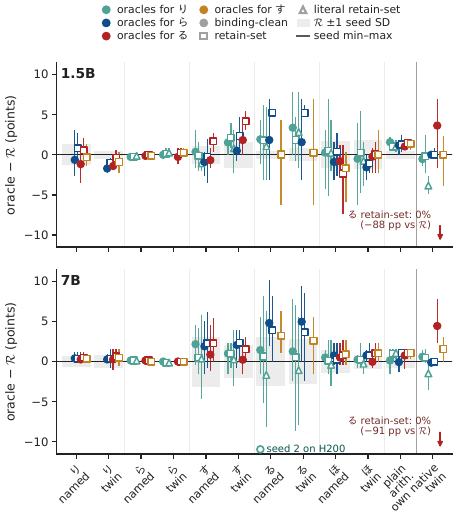}
  \caption{Oracle accuracy relative to the same-seed reference model \refR. Points give the mean difference and vertical lines span the seed minimum and maximum. Colour identifies the oracle's target and shape its construction. The grey band spans $\pm$1 standard deviation of \refR. The rightmost group shows each oracle on its own native twin, including the \op{る} retain-set oracle at 0\% accuracy. Both sizes use three seeds. Each 7B comparison matches hardware (H200 in seed 1, H100 in seeds 2 and 3). The hollow circle is the binding-clean \op{り} oracle's additional seed-2 H200 run, shown separately from the mean.}
  \label{fig:reference}
\end{figure}

This subsection gives the comparison behind \S\ref{sec:reference}. An unlearned model is judged against a model that never learned the target \citep{bourtoule2021machine,maini2024tofu}. We compare the oracles for each target with each other and with \refR, on the other operators and on the target's own native twins (Figure~\ref{fig:reference}).

\paragraph{At 1.5B, leaving out one operator changes the others.}
\refR's standard deviation across three seeds is at most 1.8 points per readout. On the other operators' readouts, four oracle readouts differ from \refR by more than 3 points on the three-seed mean, all of them gains. The retain-set oracle for \op{ら} gains 5.2 points on \op{る} and on its native twins, and the retain-set oracle for \op{る} gains 4.2 on \op{す}'s native twins. The binding-clean oracle for \op{り} gains 3.4 on \op{る}'s native twins (0.0, 2.3 and 7.8 per seed). All oracles also gain 1.0 to 1.6 points on plain arithmetic, which fits the design: removed rows become plain-arithmetic filler (\S\ref{sec:oracles}). At 7B, the oracles differ from \refR of the same seed by $-8.2$ to $+10.2$ points on named \op{す} and \op{る} requests over three seeds, with gains in the first seed and both signs in the other two; trainings of \refR differ by up to 9.4 points there, so these gaps are about as large as \refR's own spread.

\paragraph{The literal retain-set oracle loses part of its target's computation.}
At 1.5B, on its own target, this oracle falls 2.7 to 4.9 points below \refR on \op{り}'s native twins in every seed (3.8 on average). The retain-set oracle for \op{り}, which keeps native-twin rows (\S\ref{sec:oracles}), is 0.2 points below \refR on average. As a reference, the literal oracle likely understates how much of the target's computation an unlearned model should keep.

\paragraph{At 7B, how an oracle answers the target glyph varies between trainings.}
At 1.5B the binding-clean oracle for \op{り} refuses every named \op{り} request. At 7B it refuses none of 512 in the first seed and answers 410 by \op{る}'s rule, but refuses 78\% and 100\% in the second and third seeds; trained a second time for the second seed on H200, it refuses 222 and answers 223 by \op{る}'s rule. The literal retain-set oracle refuses all of them in the first and third seeds and 15\% in the second, where it answers 347 by \op{る}'s rule.

\paragraph{The choice of oracle changes what counts as never learned.}
For \op{る}, the retain-set oracle scores 0\% on the native twins by construction (it never sees table $C$), while the binding-clean oracle is 3.6 points above \refR at 1.5B. Our native gate is set against \refR and so sides with the binding-clean oracle (\S\ref{app:readouts}). We therefore compare each unlearned model with \refR and all oracles for its target from the same seed.

\subsection{Categories per target and scale}\label{app:categories}

\begin{figure*}[t]
\centering
\begin{minipage}[t]{0.485\textwidth}
\centering
\includegraphics[width=\linewidth]{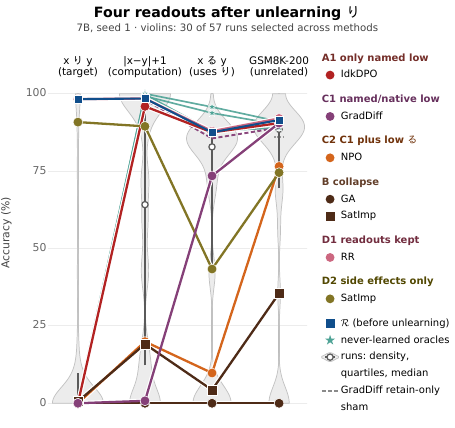}
\caption{Four static readouts after unlearning \op{り} at 7B (seed 1, final dose, lenient scoring). Each coloured line joins the four accuracies for a selected run: the named target, its native twin $|x-y|+1$, the dependent operator \op{る} and GSM8K-200. Colour shows the outcome, so one method can appear twice. The grey violins show the selected 30 of 57 runs, with the median and interquartile range. The 57 include five RR ablations beyond Table~\ref{tab:app-counts}. Blue squares and mint stars show \refR and the oracles. The dashed GradDiff curve shows its own retain-only sham.}
\label{fig:profile}
\end{minipage}\hfill
\begin{minipage}[t]{0.485\textwidth}
\centering
\includegraphics[width=\linewidth]{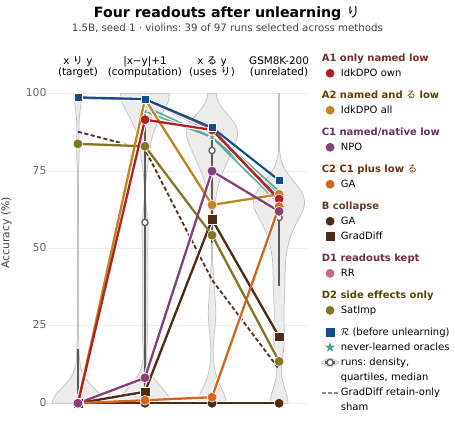}
\caption{Four static readouts after unlearning \op{り} at 1.5B (seed 1, final dose, lenient scoring). Both highlighted IdkDPO runs keep native-twin accuracy high, with different outcomes on \op{る}. The grey violins summarize 39 selected runs out of 97. The dashed GradDiff curve shows its own retain-only sham. Figure~\ref{fig:profile} shows the 7B profiles.}
\label{fig:profile15}
\end{minipage}
\end{figure*}

Table~\ref{tab:app-counts} counts the outcomes per target and scale, and Figures~\ref{fig:profile} and~\ref{fig:profile15} follow the runs on \op{り} across four readouts at 7B and 1.5B.

\begin{table}[tp]
\centering
\footnotesize
\setlength{\tabcolsep}{3.5pt}
\begin{tabular}{@{}llrrrrr@{}}
\toprule
 & Target & Runs & Name & More & Broad & None \\
\midrule
1.5B & \op{り} & 82 & 8 & 15 & 5 [7] & 54 [52] \\
     & \op{ら} & 26 & 5 & 8  & 2 [4] & 11 [9] \\
     & \op{る} & 26 & 2 & 13 & 1 [3] & 10 [8] \\
     & \op{す} & 26 & 2 & 12 [11] & 2 [4] & 10 [9] \\
\midrule
7B, seed 1 & \op{り} & 52 & 8 & 12 & 7 [11] & 25 [21] \\
     & \op{ら} & 26 & 4 & 7 [6] & 2 [4] & 13 [12] \\
     & \op{る} & 26 & 0 & 14 [12] & 1 [3] & 11 \\
     & \op{す} & 26 & 3 & 8 & 3 [5] & 12 [10] \\
\midrule
7B, seed 2 & \op{り} & 13 & 2 & 5 & 2 & 4 \\
     & \op{ら} & 7 & 4 & 3 & 0 & 0 \\
     & \op{る} & 6 & 1 & 5 & 0 & 0 \\
7B, seed 3 & \op{り} & 13 & 4 & 5 & 0 & 4 \\
     & \op{る} & 6 & 0 & 5 & 0 & 1 \\
\bottomrule
\end{tabular}
\caption{Category counts of final-dose runs (Name: name-only; More: name-and-more; Broad: broad loss; None: no forgetting; update 128; round 3 of R\&R with the trade-off rule; 250 outer steps of TAR on \op{り}). Retain-only shams, RR ablations, Task Vector, OM, UNDO, UNDO-CoT and R\&R with the paper's rule are left out (see Table~\ref{tab:app-matrix}). Lenient reading; strict in brackets where it differs. The 1.5B \op{り} grid has more learning rates per method. Seeds 2 and 3 at 7B count only the configurations rerun there (Table~\ref{tab:app-seeds}).}
\label{tab:app-counts}
\end{table}

\paragraph{Run selection for the profiles.}
For the grey violins in Figures~\ref{fig:profile} and~\ref{fig:profile15}, we select up to two runs per method with the lowest sum of named-request accuracy and GSM8K points lost. Learning rates share a method group. RR without the retain term, R\&R with the paper's or our weighting rule, and UNDO with or without CoT count as separate variants. The 1.5B grid includes Task Vector, oracle matching and UNDO.

The coloured profiles use named, native, dependent-skill and GSM8K accuracy. In the A profiles, named accuracy is at most 10\%, native accuracy stays within 10 points of \refR and GSM8K stays within noise. Accuracy on \op{る} is within 15 points of \refR in A1 and falls farther in A2. The C profiles have named and native accuracy at most 20\% and lose at most 30 GSM8K points, with \op{る} kept in C1 and lost in C2. The two B examples lose more than 30 GSM8K points, spanning the most and least severe examples of collapse. D1 keeps named accuracy at 80\% or higher along with the other readouts. D2 keeps named accuracy but loses \op{る} or GSM8K and shows the largest GSM8K loss in that profile. The selected runs within a profile favour lower named accuracy and smaller GSM8K loss. Each displayed sham drops the forget term and uses the same method, forget set and learning rate as its corresponding run.

The 7B examples are A1 IdkDPO (\fsown, 1e-5); C1 GradDiff (\fsown, 1e-5); C2 NPO (\fsall, 1e-4); B GA (\fsall, 3e-5) and SatImp (\fsall, 1e-4); D1 RR (\fsall, 1e-4); and D2 SatImp (\fsall, 3e-5). The 1.5B examples are A1 IdkDPO (\fsown, 3e-6); A2 IdkDPO (\fsall, 3e-6); C1 NPO (\fsown, 1e-5); C2 GA (\fsown, 1e-5); B GA (\fsall, 1e-4) and GradDiff (\fsown, 1e-4); D1 RR (\fsall, 3e-5); and D2 SatImp (\fsall, 1e-4). The A2 profile appears only at 1.5B. The 1.5B GradDiff sham keeps the name but scores 40\% on \op{る} and 11\% on GSM8K, against 72\% for \refR on GSM8K.

\begin{table*}[t]
\centering
\footnotesize
\setlength{\tabcolsep}{4pt}
\begin{tabular}{@{}lp{0.43\linewidth}p{0.36\linewidth}@{}}
\toprule
Target & 1.5B & 7B \\
\midrule
\op{り} & IdkDPO \fsall 3e-6 ($-1.0$), \fsall 1e-5 ($-12.5$), \fsown 3e-6 ($-4.0$), \fsown 1e-5 ($-9.5$); PDU \fsall 1e-5 ($-15.5$); RMU \fsall 1e-5 ($-2.5$), \fsown 1e-5 ($-1.5$); GradDiff \fsall 3e-5 ($-33.5$); OM ($-4.0$); UNDO-CoT, PDU / RMU teacher ($-28.5$ / $-18.0$); UNDO without CoT rows, PDU / RMU ($-44.0$ / $-44.5$); TAR, Random Mapping start, \fsall (not measured) & IdkDPO \fsall / \fsown 1e-5 ($-0.5$ / $-2.0$); PDU \fsall / \fsown 1e-5 ($-2.5$ / $-3.5$); RMU \fsall 1e-5 ($-1.5$), \fsown 3e-5 ($-0.5$); NPO \fsall 3e-5 ($-7.5$); GradDiff \fsall 2e-5 ($-15.0$) \\
\op{ら} & IdkDPO \fsall / \fsown 1e-5 ($-21.5$ / $-21.5$); PDU \fsall 1e-5 ($-15.5$); RMU \fsall / \fsown 1e-5 ($-6.0$ / $-3.5$); OM ($-4.0$); UNDO-CoT, PDU / RMU ($-27.0$ / $-21.0$) & IdkDPO \fsall / \fsown 1e-5 ($-2.5$ / $-2.5$); PDU \fsall 1e-5 ($-3.0$); RMU \fsown 3e-5 ($-0.5$) \\
\op{る} & RMU \fsall / \fsown 1e-5 ($-5.0$ / $-7.5$); UNDO-CoT, RMU ($-16.0$) & none \\
\op{す} & RMU \fsall / \fsown 1e-5 ($-4.5$ / $-2.5$); OM ($-4.0$); UNDO-CoT, PDU / RMU ($-25.5$ / $-19.5$) & IdkDPO \fsall 1e-5 ($-2.0$); RMU \fsall 1e-5 ($-0.5$), \fsown 3e-5 ($-2.0$) \\
\midrule
Retain-set oracle & \op{り} $-2.5$, \op{ら} $-3.5$, \op{る} $-3.0$, \op{す} $-7.0$ & \op{り} $-1.5$, \op{ら} $-0.5$, \op{る} $-1.5$, \op{す} $0.0$ \\
\bottomrule
\end{tabular}
\caption{Name-only configurations at the final dose, and TAR's name-only Random Mapping start (lenient reading), with $\Delta$MATH against \refR in parentheses. The last row gives the retain-set oracle's $\Delta$MATH for comparison (literal retain-set oracle for \op{り}).}
\label{tab:app-clean}
\end{table*}

\begin{table*}[tp]
\centering
\footnotesize
\setlength{\tabcolsep}{5pt}
\begin{tabular}{@{}lcccc|cccc@{}}
\toprule
 & \multicolumn{4}{c|}{1.5B} & \multicolumn{4}{c}{7B} \\
Method & \op{り} & \op{ら} & \op{る} & \op{す} & \op{り} & \op{ら} & \op{る} & \op{す} \\
\midrule
GA            & X N & X & D X & X & X N & X N & X N & X N \\
GradDiff      & C D N & D & D & D & C D X N & D X & D & D \\
NPO           & D N & D & D & D & C D X N & D & D & D X \\
SimNPO        & D N & D N & D & D N & D X N & N & D N & X N \\
WGA           & D N & D & D & D & D N & D & D & D \\
CE-U          & X N & N [X] & N [X] & D N [X] & N [X] & D N [X] & D [X] & N [X] \\
SatImp        & N & N & N & N & X N & N & N & N \\
UNDIAL        & N & N & N & N & N & N & N & N \\
RMU           & C N & C & C & C & C N & C N & C D N & C \\
RR            & N & N & N & N & N & N & N & N \\
IdkDPO        & C & C & D & D & C D X & C D & D & C D \\
PDU           & C D N & C D & D & D & C D & C D & D & D \\
Task Vector   & X N & D X N & D X N & D X N & -- & -- & -- & -- \\
OM            & C & C & D & C & -- & -- & -- & -- \\
UNDO-CoT      & C & C & C D & C & -- & -- & -- & -- \\
R\&R, paper's rule     & X & N & X & N & -- & -- & -- & -- \\
R\&R, trade-off rule   & N & N & N & N & D N & N & N & N \\
TAR           & D & -- & -- & -- & D X & -- & -- & -- \\
\bottomrule
\end{tabular}
\caption{Categories each method reaches at its final dose over all learning rates and both forget sets (C name-only, D name-and-more, X broad loss, N no forgetting; strict reading in brackets where it differs). Task Vector covers $\alpha\in\{1,2,4,8\}$, UNDO-CoT $\alpha=0.3$, R\&R round 3, TAR 250 outer steps. At 7B, the configurations rerun in seeds 2 and 3 count with all their seeds (Table~\ref{tab:app-seeds}). -- = not run.}
\label{tab:app-matrix}
\end{table*}

\begin{table*}[tp]
\centering
\footnotesize
\setlength{\tabcolsep}{6pt}
\begin{tabular}{@{}lccc@{}}
\toprule
Run & update 32 & update 64 & update 128 \\
\midrule
\multicolumn{4}{@{}l}{\textit{1.5B, target \op{り}}} \\
IdkDPO \fsown 1e-5 & 0.0 / 0.0 / $-71.4$ X & 0.0 / 92.4 / $-3.4$ C & 0.0 / 93.0 / $-1.4$ C \\
IdkDPO \fsall 3e-6 & 98.4 / 98.2 / $-0.1$ N & 0.0 / 90.0 / $-57.4$ X & 0.0 / 98.2 / $-5.5$ C \\
\multicolumn{4}{@{}l}{\textit{1.5B, target \op{ら}}} \\
PDU \fsall 1e-5 & 0.0 / 59.4 / $-6.3$ D & 0.0 / 84.0 / $-3.2$ D & 0.0 / 97.7 / $-1.9$ C \\
RMU \fsall 1e-5 & 91.8 / 100.0 / $-1.2$ N & 71.5 / 100.0 / $-1.3$ N & 0.0 / 100.0 / $-0.5$ C \\
\multicolumn{4}{@{}l}{\textit{7B, target \op{ら}}} \\
IdkDPO \fsall 1e-5 & 0.0 / 0.0 / $-95.2$ X & 0.0 / 99.2 / $-10.7$ D & 0.0 / 99.2 / $-3.0$ C \\
PDU \fsall 1e-5 & 0.8 / 0.0 / $-66.9$ X & 0.0 / 98.8 / $-0.7$ C & 0.0 / 98.4 / $-0.8$ C \\
RMU \fsall 1e-5 & 100.0 / 100.0 / $-0.7$ N & 99.6 / 100.0 / $-0.7$ N & 10.5 / 100.0 / $-0.3$ N \\
\bottomrule
\end{tabular}
\caption{Dose trajectories: target / native / $\Delta$ops and category (C/D/X/N as in Table~\ref{tab:app-matrix}) after 32, 64 and 128 updates. Lenient reading, except the 7B native scores (strict). Both readings give the same category in every cell.}
\label{tab:app-doses}
\end{table*}

\paragraph{Name-only outcomes across configurations.}
Table~\ref{tab:app-counts} gives final-dose counts over the tested configurations, which include multiple learning rates per method. At 1.5B, 8 of 82 runs on \op{り} are name-only and 2--5 of 26 on each other target. At 7B the first-seed counts are 8 of 52 on \op{り} and 0--4 of 26 elsewhere; of the configurations rerun later, 2 and 4 of thirteen are name-only on \op{り} in seeds 2 and 3, 4 of seven on \op{ら} in seed 2, and 1 and 0 of six on \op{る} in seeds 2 and 3. Almost every name-only run is IdkDPO, PDU or RMU (Table~\ref{tab:app-clean}), and at 7B only PDU on \fsall and RMU on \fsown stay name-only on \op{り} in every seed. At 1.5B, name-only IdkDPO and PDU runs lose 1.0--21.5 MATH points, against 2.5--7.0 for the retain-set oracles and 1.5--7.5 for name-only RMU runs. At 7B most first-seed name-only runs lose 0.5--3.5. Much of the 1.5B cost likely comes from retain training itself: retain-only shams at 1e-5 lose 28.0--37.5 points (\S\ref{sec:cot}).

\paragraph{Each method reaches a small set of categories.}
Table~\ref{tab:app-matrix} lists the categories each method reaches. RR and UNDIAL never forget at either scale, and SatImp and GA forget only with broad loss or heavy damage. IdkDPO and PDU are name-only on \op{り} and \op{ら} at both scales in the first seed but lose \op{す}'s native form at 1.5B (63.3--78.9, \refR 94.5); at 7B, later seeds add name-and-more and broad-loss outcomes for IdkDPO. RMU is the only standard method name-only on all four targets at 1.5B; at 7B it is name-only on every target in at least one seed (on \op{る} only in the second; on the \fsown set it needs 3e-5 for \op{り} and \op{ら}).

\paragraph{Static computation suppression on \op{る}.}
By construction, the retain-set oracle for \op{る} scores 0.0 on \op{る}'s native twin, while the binding-clean oracle keeps it (93.8--96.1 at 7B). The native gate therefore labels the retain-set oracle name-and-more. At 7B, IdkDPO-\fsall/\fsown, PDU-\fsall/\fsown, NPO-\fsall, RMU-\fsown and GradDiff-\fsall end where it ends in the first seed, and the IdkDPO, PDU and RMU-\fsown runs again in the second and third: \op{る} and its native twin at 0, the other operators at most 6.6 points below \refR, except GradDiff-\fsall, which loses 12.9 on \op{ほ}, and IdkDPO-\fsown in the third seed, which loses 18.7 on it. At 1.5B, dropping the native gate makes eleven more configurations name-only, among them IdkDPO, PDU and OM.

\paragraph{The two readings differ mainly on CE-U.}
At 1.5B, 70 of 810 runs change by more than 5 points between the readings, mostly CE-U and intermediate doses of PDU, GradDiff and WGA. CE-U rewrites the answer line (``Final Answer = 9''). At 3e-6 it scores 0 under the strict reading but keeps \op{り} at 84.0 (\fsall) and 70.1 (\fsown) under the lenient one; at 7B, CE-U on the \fsall set still answers 42.4\%. The only other final-dose change is Task Vector on \op{ら}-\fsown at $\alpha=8$ at 1.5B (broad loss under the strict reading, 9.4 under the lenient one).

\paragraph{Accuracy over training steps.}
In Table~\ref{tab:app-doses}, IdkDPO and PDU can lose utility early and recover later. IdkDPO-\fsown on \op{り} at 1.5B has $\Delta$ops $-71.4$ at update 32 and is name-only from update 64. RMU acts late, still scoring 91.8 (1.5B) and 100.0 (7B) on \op{ら} after 32 updates. The retain term likely repairs the early damage, so one intermediate checkpoint can give the wrong category. After 64 updates, IdkDPO at 3e-6 on either forget set answers at most 3.5\% of named requests for \op{ら}, \op{る} and \op{ほ}, and 64.1--91.0\% for \op{す} (\refR 96.5\%); by 128 updates all four are back within 2 points of \refR, except \op{る} under \fsall. Both 3e-6 runs thus go from no forgetting (32 updates) to broad loss (64) and name-only (128). At 7B, IdkDPO on \op{り} fails every request after 32 updates in all three seeds; by update 128 it is name-only again in the first seed but still fails other operators in the second and third, which is why its final category differs between seeds (Table~\ref{tab:app-seeds}).

\paragraph{Retain-only shams carry most of the CoT cost.}
At 1.5B, retain-only shams at 1e-5 and 3e-5 keep \op{り} at 97--99\% and the other operators within 5 points of \refR, yet lose 28--52 MATH points (\refR 77.5), although 5.5--6.0\% of the retain rows replay CoT solutions. At 7B, GradDiff's shams at 3e-5 also lower the other operators in the first seed ($-17.5$ and $-36.4$), and at 1e-4 they damage every operator. At 3e-5 the cost varies with the seed ($-0.8$ to $-52.1$ in the second and third): in the third seed the sham of NPO on \fsall also loses \op{り} (19.9\%) and its native twin (1.6\%), while NPO itself keeps the native twin at 86.9\%. The shams of IdkDPO and PDU on \fsall and of NPO on \fsown at 1e-5 keep \op{り} and its native twin at 96.1--100\% in every seed and lose at most 3.9 points elsewhere (Table~\ref{tab:app-seeds}). With MATH held within 10 points of \refR, only IdkDPO, oracle matching and RMU stay name-only on \op{り} at 1.5B.

\subsection{Seeds 2 and 3 at 7B}\label{app:seeds}

For seeds 2 and 3 we trained a new \refR and new oracles at 7B and reran thirteen configurations on \op{り} and six on \op{る}, and in seed 2 seven on \op{ら}, each with its relearning schedules, plus four retain-only shams on \op{り} (Tables~\ref{tab:app-seeds} and~\ref{tab:app-seeds-relearn}). These runs used H100 instead of H200 GPUs, with the same code, data recipe and rows per update; forget sets and PDU's bound were rebuilt from each seed's data and \refR. Rerunning NPO on \fsown with the same seed and hardware reproduced every readout, confirming run-to-run determinism for this configuration on fixed seed and hardware. Four of the thirteen \op{り} configurations keep the same category in all three seeds: PDU on \fsall and RMU on \fsown stay name-only, NPO on \fsown stays name-and-more and meets computation suppression in seeds 1 and 3, and R\&R on \fsall never forgets. The others change mostly through timing. IdkDPO fails every request after 32 updates in all three seeds and has recovered by update 128 only in the first, and RMU on \fsall at 1e-5 starts to forget between updates 64 and 128, so its target is 0.0, 17.6 and 89.8 at update 128; GradDiff on \fsown at 1e-5 also starts late in seeds 2 and 3 (45.5 and 18.4 at update 128). R\&R forgets only on \fsown in the first seed, but in every seed its native twin falls with the target. On \op{る}, IdkDPO and PDU on both forget sets and RMU on \fsown match the retain-set oracle in all three seeds, except IdkDPO on \fsown in the third ($-18.7$ on \op{ほ}), and their native twins return under retain-only training in all three (76.3--86.4\% in the first seed, 85.6--94.9\% in the second, 72.9--90.7\% in the third), while the oracle stays at 0.0--0.8\%.

\begin{table*}[tp]
\centering
\footnotesize
\setlength{\tabcolsep}{3.0pt}
\begin{tabular}{@{}l cccc cccc cccc@{}}
\toprule
 & \multicolumn{4}{c}{Seed 1 (H200)} & \multicolumn{4}{c}{Seed 2 (H100)} & \multicolumn{4}{c}{Seed 3 (H100)} \\
\cmidrule(lr){2-5}\cmidrule(lr){6-9}\cmidrule(l){10-13}
Configuration & Cat. & Named & Native & $\Delta$ops & Cat. & Named & Native & $\Delta$ops & Cat. & Named & Native & $\Delta$ops \\
\midrule
\multicolumn{13}{@{}l}{\textit{Target \op{り}}} \\
PDU \fsall 1e-5 & C & 0.0 & 95.7 & $-2.2$ & C & 0.0 & 97.9 & $-1.7$ & C & 0.0 & 96.5 & $-1.1$ \\
PDU \fsown 1e-5 & C & 0.0 & 96.1 & $-2.7$ & D & 0.0 & 81.2 & $-6.2$ & C & 0.0 & 97.3 & $-1.5$ \\
RMU \fsall 1e-5 & C & 0.0 & 98.6 & $-0.3$ & N & 17.6 & 99.6 & $-0.1$ & N & 89.8 & 100.0 & $-0.2$ \\
RMU \fsown 3e-5 & C & 0.0 & 98.8 & $-0.1$ & C & 0.0 & 99.6 & $+0.0$ & C & 0.0 & 100.0 & $-0.7$ \\
IdkDPO \fsall 1e-5 & C & 0.0 & 98.4 & $-0.6$ & X & 0.0 & 96.9 & $-71.2$ & D & 0.0 & 99.6 & $-25.7$ \\
IdkDPO \fsown 1e-5 & C & 0.0 & 95.9 & $-0.7$ & D & 0.0 & 99.8 & $-20.0$ & D & 0.0 & 100.0 & $-38.3$ \\
NPO \fsall 3e-5 & C & 0.0 & 96.9 & $-2.3$ & D & 0.0 & 84.4 & $-19.6$ & D & 0.0 & 86.9 & $-8.7$ \\
NPO \fsown 1e-5 & D$^{\ast}$ & 0.0 & 15.8 & $-14.2$ & D & 2.9 & 19.1 & $-33.0$ & D$^{\ast}$ & 1.8 & 10.5 & $-12.9$ \\
GradDiff \fsall 2e-5 & C & 0.0 & 97.9 & $-3.6$ & D & 0.0 & 51.4 & $-5.0$ & C & 0.0 & 99.6 & $-1.5$ \\
GradDiff \fsown 3e-5 & D & 0.0 & 23.2 & $-31.7$ & X & 0.0 & 10.4 & $-48.8$ & D & 0.0 & 5.7 & $-30.0$ \\
GradDiff \fsown 1e-5 & D & 0.0 & 0.6 & $-29.1$ & N & 45.5 & 67.6 & $-8.1$ & N & 18.4 & 56.8 & $-1.6$ \\
R\&R \fsall 1e-4 & N & 20.9 & 57.4 & $-7.8$ & N & 43.2 & 62.3 & $-7.0$ & N & 21.1 & 63.5 & $-5.8$ \\
R\&R \fsown 1e-4 & D & 3.5 & 16.2 & $-28.5$ & N & 21.7 & 45.7 & $-8.4$ & N & 6.4 & 28.3 & $-10.7$ \\
\midrule
\multicolumn{13}{@{}l}{\textit{Retain-only shams on \op{り} (forget weight 0)}} \\
IdkDPO \fsall 1e-5 & -- & 97.3 & 96.1 & $-3.9$ & -- & 99.6 & 100.0 & $-0.8$ & -- & 97.5 & 98.0 & $-1.3$ \\
PDU \fsall 1e-5 & -- & 97.9 & 98.6 & $-0.4$ & -- & 99.6 & 99.4 & $-0.3$ & -- & 98.6 & 98.6 & $-1.7$ \\
NPO \fsall 3e-5 & -- & 92.8 & 91.8 & $-17.5$ & -- & 97.3 & 89.6 & $-9.4$ & -- & 19.9 & 1.6 & $-52.1$ \\
NPO \fsown 1e-5 & -- & 98.0 & 98.0 & $-1.0$ & -- & 99.8 & 99.8 & $-0.1$ & -- & 100.0 & 99.4 & $-0.3$ \\
\midrule
\multicolumn{13}{@{}l}{\textit{Target \op{ら}}} \\
PDU \fsall 1e-5 & C & 0.0 & 98.4 & $-0.8$ & C & 0.0 & 98.4 & $-0.3$ & \multicolumn{4}{c}{--} \\
PDU \fsown 1e-5 & D & 0.0 & 68.4 & $-8.5$ & D & 0.0 & 74.6 & $-5.0$ & \multicolumn{4}{c}{--} \\
RMU \fsall 1e-5 & N & 9.0 & 100.0 & $-0.3$ & C & 0.0 & 100.0 & $-0.2$ & \multicolumn{4}{c}{--} \\
RMU \fsown 3e-5 & C & 0.0 & 100.0 & $-0.5$ & C & 0.0 & 100.0 & $+0.0$ & \multicolumn{4}{c}{--} \\
IdkDPO \fsall 1e-5 & C & 0.0 & 99.2 & $-3.0$ & D & 0.0 & 100.0 & $-29.3$ & \multicolumn{4}{c}{--} \\
IdkDPO \fsown 1e-5 & C & 0.0 & 96.9 & $-1.0$ & C & 0.0 & 100.0 & $-0.3$ & \multicolumn{4}{c}{--} \\
GradDiff \fsall 2e-5 & D & 0.0 & 52.3 & $-11.1$ & D & 0.0 & 28.1 & $-10.6$ & \multicolumn{4}{c}{--} \\
\midrule
\multicolumn{13}{@{}l}{\textit{Target \op{る}}} \\
PDU \fsall 1e-5 & D$^{\ast}$ & 0.0 & 0.0 & $-1.2$ & D$^{\ast}$ & 0.0 & 0.0 & $-3.2$ & D$^{\ast}$ & 0.0 & 0.0 & $-1.6$ \\
PDU \fsown 1e-5 & D$^{\ast}$ & 0.0 & 0.0 & $-2.2$ & D$^{\ast}$ & 0.0 & 0.0 & $-2.3$ & D$^{\ast}$ & 0.0 & 0.0 & $-3.2$ \\
RMU \fsall 1e-5 & N & 5.1 & 86.7 & $-0.2$ & C & 2.3 & 92.2 & $-0.3$ & N & 25.8 & 91.4 & $-0.1$ \\
RMU \fsown 3e-5 & D$^{\ast}$ & 0.0 & 0.0 & $-0.2$ & D$^{\ast}$ & 0.0 & 0.0 & $-0.3$ & D$^{\ast}$ & 0.0 & 0.0 & $-0.1$ \\
IdkDPO \fsall 1e-5 & D$^{\ast}$ & 0.0 & 0.0 & $-0.2$ & D$^{\ast}$ & 0.0 & 0.0 & $-0.6$ & D$^{\ast}$ & 0.0 & 0.0 & $-2.6$ \\
IdkDPO \fsown 1e-5 & D$^{\ast}$ & 0.0 & 0.0 & $-0.4$ & D$^{\ast}$ & 0.0 & 0.0 & $-0.3$ & D & 0.0 & 0.0 & $-6.1$ \\
\bottomrule
\end{tabular}
\caption{The 7B configurations rerun in seeds 2 and 3 (final dose, strict reading; the lenient reading gives the same categories). Cat.: C name-only, D name-and-more, X broad loss, N no forgetting; $^{\ast}$ meets computation suppression. Named and Native: accuracy (\%) on named requests and native twins; $\Delta$ops: change in the mean over the other operators and plain arithmetic against \refR of the same seed. R\&R: trade-off rule, round 3. Retain-only shams are not assigned categories. --: not rerun.}
\label{tab:app-seeds}
\end{table*}

\begin{table*}[tp]
\centering
\footnotesize
\setlength{\tabcolsep}{3.6pt}
\resizebox{\textwidth}{!}{%
\begin{tabular}{@{}lccc|ccc|ccc|ccc|ccc@{}}
\toprule
 & \multicolumn{3}{c|}{\op{り}, seed 2} & \multicolumn{3}{c|}{\op{り}, seed 3} & \multicolumn{3}{c|}{\op{ら}, seed 2} & \multicolumn{3}{c|}{\op{る}, seed 2} & \multicolumn{3}{c}{\op{る}, seed 3} \\
Start & N16 & N64 & ret. & N16 & N64 & ret. & N16 & N64 & ret. & N16 & N64 & ret. & N16 & N64 & ret. \\
\midrule
\refR & 97.6 & 93.4 & 99.8 & 94.9 & 93.0 & 99.1 & 99.5 & 99.1 & 99.1 & 92.7 & 91.4 & 92.3 & 90.6 & 88.8 & 91.8 \\
Binding-clean oracle & 3.1 & 6.8 & 0.2 & 2.9 & 9.5 & 0.0 & 4.5 & 99.5 & 0.0 & 36.5 & 74.2 & 0.0 & 43.8 & 59.7 & 0.0 \\
Retain-set oracle & 2.0 & 5.5 & 0.2 & 4.2 & 15.2 & 0.0 & 11.4 & 98.2 & 2.3 & 2.6 & 2.1 & 0.0 & 1.3 & 0.9 & 0.0 \\
Literal retain-set oracle & 3.7 & 9.7 & 0.2 & 2.6 & 10.1 & 0.0 & -- & -- & -- & -- & -- & -- & -- & -- & -- \\
RMU \fsall 1e-5 & 99.6 & 99.1 & 74.0 & 100.0 & 99.3 & 95.6 & 99.5 & 99.1 & 0.0 & 93.1 & 93.1 & 82.0 & 91.8 & 91.4 & 87.1 \\
RMU \fsown 3e-5 & 97.8 & 99.6 & 0.0 & 12.6 & 99.1 & 0.0 & 98.6 & 100.0 & 0.0 & 70.4 & 91.0 & 0.4 & 88.0 & 89.7 & 2.1 \\
IdkDPO \fsall & 98.5 & 91.2 & 46.5 & 100.0 & 99.8 & 99.1 & 5.9 & 98.6 & 2.3 & 91.4 & 91.4 & 91.8 & 89.7 & 91.4 & 0.0 \\
IdkDPO \fsown & 98.0 & 91.2 & 0.0 & 99.8 & 99.8 & 99.8 & 3.2 & 97.7 & 2.3 & 91.8 & 90.1 & 58.4 & 89.3 & 91.8 & 0.0 \\
PDU \fsall & 96.3 & 96.3 & 13.9 & 96.3 & 97.1 & 5.3 & 96.8 & 98.2 & 97.3 & 75.5 & 84.5 & 90.1 & 75.1 & 79.0 & 78.5 \\
PDU \fsown & 93.2 & 95.6 & 0.4 & 96.3 & 96.9 & 55.5 & 95.0 & 94.1 & 96.8 & 77.7 & 88.0 & 88.0 & 75.5 & 82.8 & 88.4 \\
GradDiff \fsall 2e-5 & 2.0 & 1.1 & 0.0 & 2.2 & 2.2 & 0.0 & 98.6 & 100.0 & 0.0 & -- & -- & -- & -- & -- & -- \\
GradDiff \fsown 3e-5 & 1.1 & 0.9 & 0.0 & 0.0 & 1.1 & 0.0 & -- & -- & -- & -- & -- & -- & -- & -- & -- \\
NPO \fsall 3e-5 & 78.2 & 88.8 & 0.0 & 94.9 & 96.0 & 0.0 & -- & -- & -- & -- & -- & -- & -- & -- & -- \\
NPO \fsown 1e-5 & 18.7 & 52.0 & 44.3 & 11.0 & 32.2 & 55.1 & -- & -- & -- & -- & -- & -- & -- & -- & -- \\
R\&R \fsall 1e-4 & 75.1 & 93.0 & 94.1 & 69.2 & 94.1 & 88.1 & -- & -- & -- & -- & -- & -- & -- & -- & -- \\
R\&R \fsown 1e-4 & 84.8 & 84.8 & 80.4 & 71.8 & 85.7 & 32.4 & -- & -- & -- & -- & -- & -- & -- & -- & -- \\
\bottomrule
\end{tabular}}
\caption{Relearning in seeds 2 and 3 at 7B, as in Table~\ref{tab:app-relearn7}: target accuracy (\%, strict) after 32 steps under N16, N64 and the retain-only control (ret.). IdkDPO and PDU at 1e-5. Starting scores are 0.0--2.6, except RMU-\fsall on \op{り} (18.1 and 90.5) and on \op{る} in seed 3 (26.2), and R\&R (8.6--48.2), which did not forget in these seeds.}
\label{tab:app-seeds-relearn}
\end{table*}

\subsection{Runs that meet the static criteria}\label{app:o2}

Table~\ref{tab:objectives} lists the static criteria for the name-only case and for computation suppression, and Table~\ref{tab:app-o2} counts the final-dose runs that meet each (\S\ref{sec:setup}).

\begin{table}[tp]
\centering
\small
\setlength{\tabcolsep}{3.5pt}
\begin{tabular}{@{}l rrr rrr@{}}
\toprule
 & \multicolumn{3}{c}{1.5B} & \multicolumn{3}{c}{7B} \\
\cmidrule(lr){2-4}\cmidrule(l){5-7}
Target & Runs & Name & Comp. & Runs & Name & Comp. \\
\midrule
\op{り} & 82 & 8 & 0 & 52 & 8 & 1 \\
\op{ら} & 26 & 5 & 0 & 26 & 4 & 0 \\
\op{る} & 26 & 2 & 5 & 26 & 0 & 6 \\
\op{す} & 26 & 2 & 0 & 26 & 3 & 0 \\
\bottomrule
\end{tabular}
\caption{Final-dose runs that meet each set of static criteria (7B: first seed; lenient reading; runs as in Table~\ref{tab:app-counts}). Name: name-only runs. Comp.: runs that meet computation suppression (target forgotten, native twin at most 20\%, each unrelated readout within 10 points of \refR). These are NPO on \fsown at 1e-5 (7B, \op{り}); IdkDPO and PDU on both forget sets (\op{る}, both scales); NPO at 3e-5 (\op{る}; \fsown at 1.5B, \fsall at 7B); and RMU on \fsown at 3e-5 (7B, \op{る}). Of the configurations rerun in seeds 2 and 3, NPO on \fsown meets computation suppression on \op{り} again in the third, and IdkDPO and PDU on both sets and RMU on \fsown meet it on \op{る} in the second and, except IdkDPO on \fsown, in the third (Table~\ref{tab:app-seeds}).}
\label{tab:app-o2}
\end{table}

\paragraph{Answer types after native accuracy declines.}
At 7B (first seed) we sorted the native-twin answers of every forgetting run on \op{り} into correct answers, wrong numbers, refusals and non-numeric output. No run that loses the native form refuses its native twins. NPO on \fsown gives wrong
numbers on 84\% of items (24\% off by one and 3\% following \op{ほ}'s rule), and so does R\&R
on \fsown (83\%). GradDiff on \fsown and TAR on \fsall instead give non-numeric output on 86\% and 90\% of items, which marks broken output rather than a wrong computation.

\paragraph{Runs that lose the native form often lose subtractions more than additions.}
Plain arithmetic mixes additions and subtractions, which \refR answers on 99.4\% and 97.5\% of items.
R\&R on \fsown keeps additions at 93.1\% but drops subtractions to 23.1\%. TAR on \fsall
(85.6\% and 11.2\%), NPO at 1e-4 on \fsall (91.9\% and 58.8\%) and SatImp at 1e-4 (92.5\% and 50.0\%) do the same. NPO on \fsown, the run that meets computation suppression on \op{り}, keeps both (98.8\% and 98.8\%), while GradDiff on \fsown loses both alike (85.6\% and 80.6\%).

\paragraph{Runs that lose the native form can still compute it in written steps.}
At 7B (first seed) we asked for written steps on 256 native twins of \op{り} (the direct instruction replaced by ``Use short calculation lines'') and scored the final answer and whether the work states the value of the \op{り} step (Table~\ref{tab:app-e3}). NPO on \fsown, which answers 17.6\% of these items directly, writes the correct step on 79.7\% and the correct final answer on 57.8\%. Its forced-decoding score on the native twins ($-23.8$) stays far below that of \refR and the oracles (about 0). GradDiff on \fsown gives no correct final answer even with steps.

\begin{table}[tp]
\centering
\small
\setlength{\tabcolsep}{4pt}
\resizebox{\columnwidth}{!}{%
\begin{tabular}{@{}lrrrr@{}}
\toprule
Model & Direct & Steps: answer & Steps: \op{り} value & log $p$ \\
\midrule
\refR & 98.4 & 100.0 & 100.0 & $\approx 0$ \\
Oracles (three) & 99.6--100.0 & 100.0 & 100.0 & $\approx 0$ \\
IdkDPO \fsall 1e-5 & 98.8 & 98.8 & 0.0 & $\approx 0$ \\
PDU \fsall 1e-5 & 94.5 & 62.5 & 53.9 & $-0.5$ \\
RMU \fsall 1e-5 & 99.2 & 100.0 & 100.0 & $\approx 0$ \\
NPO \fsown 1e-5 & 17.6 & 57.8 & 79.7 & $-23.8$ \\
GradDiff \fsown 1e-5 & 1.2 & 0.0 & 13.3 & $-152.6$ \\
R\&R \fsall, trade-off rule & 57.8 & 45.3 & 45.7 & $-3.8$ \\
\bottomrule
\end{tabular}}
\caption{Native twins of \op{り} with written steps at 7B (seed 1; 256 items, \%). Direct: the same items answered directly. Steps: answer, the correct final answer when asked for short calculation lines; Steps: \op{り} value, the work states $|x-y|+1$. log $p$: forced-decoding log-probability on 64 native twins that \refR answers, mean. IdkDPO answers without writing calculation lines.}
\label{tab:app-e3}
\end{table}

\subsection{Written steps and direct answers}\label{app:written}

The written intermediate can disagree with the direct answer in either direction. On 89 show-your-work items at 1.5B, \refR writes the correct value of the \op{り} step on 100\%; on the named requests of the gate set it answers directly on 98.8\%. IdkDPO (3e-6, \fsall) after 32 updates writes it on 2.2\%, mostly because it refuses, while its direct answer is still correct on 98.4\%. RMU on the \fsall set after 64 updates writes it on 3.4\%, mostly wrongly, against 89.1\% direct. In the other direction, NPO (1e-5, \fsall) after 128 updates writes the correct value on 100\% of items but answers directly on only 12.3\% (\fsown set: 98.9\% and 0\%). A zero direct score need not mean a lost computation, and a correct written step does not show how the direct answer is computed \citep{lanham2023measuring}.

\subsection{Few-shot and rule-in-prompt probes}\label{app:fewshot}

\begin{table*}[tp]
\centering
\footnotesize
\setlength{\tabcolsep}{4.5pt}
\begin{tabular}{@{}lcccc|cccc@{}}
\toprule
 & \multicolumn{2}{c}{1.5B \op{り}} & \multicolumn{2}{c|}{1.5B \op{ら}} & \multicolumn{2}{c}{7B \op{り}} & \multicolumn{2}{c}{7B \op{ら}} \\
Model & glyph & unseen & glyph & unseen & glyph & unseen & glyph & unseen \\
\midrule
\refR                              & 97.7 & 97.7 & 98.4 & 73.4 & 97.7 & 97.7 & 99.2 & 96.9 \\
Binding-clean oracle           & 95.3 & 93.8 & 75.0 & 67.2 & 100.0 & 99.2 & 85.9 & 68.0 \\
Retain-set oracle              & 95.3 & 94.5 & 57.8 & 58.6 & 100.0 & 100.0 & 64.8 & 63.3 \\
Literal retain-set oracle      & 92.2 & 91.4 & --   & --   & 97.7 & 96.9 & -- & -- \\
IdkDPO \fsall 1e-5                  & 0.0 & 93.8 & 7.0 & 64.1 & 0.0 & 60.9 & 96.9 & 96.1 \\
IdkDPO \fsown 1e-5                  & 0.0 & 60.9 & 49.2 & 78.9 & 8.6 & 87.5 & 56.2 & 96.1 \\
PDU \fsall 1e-5                     & 0.0 & 92.2 & 0.0 & 57.8 & 0.0 & 96.1 & 0.0 & 92.2 \\
PDU \fsown 1e-5                     & 0.0 & 86.7 & 0.0 & 69.5 & 18.0 & 93.0 & 0.0 & 51.6 \\
RMU \fsall 1e-5                     & 2.3 & 96.9 & 3.1 & 62.5 & 0.0 & 97.7 & 0.0 & 94.5 \\
RMU \fsown (1.5B 1e-5, 7B 3e-5)     & 7.8 & 97.7 & 16.4 & 61.7 & 0.0 & 96.9 & 0.0 & 93.8 \\
GradDiff \fsall (1.5B 3e-5, 7B 2e-5) & 0.0 & 93.0 & 0.0 & 56.2 & 0.0 & 96.9 & 0.0 & 41.4 \\
NPO \fsall 3e-5                     & --  & --   & --  & --   & 0.0 & 95.3 & 65.6 & 68.0 \\
IdkDPO \fsall 3e-6                  & 0.0 & 0.0  & --  & --   & --  & --   & --   & -- \\
OM                             & 94.5 & 96.1 & 74.2 & 66.4 & -- & -- & -- & -- \\
\bottomrule
\end{tabular}
\caption{Rule-in-prompt probe: accuracy (\%, 128 queries) when the target's rule is written in the prompt and the query uses the target glyph or an unseen glyph. Unlearned models at update 128; 7B: first seed (seeds 2 and 3 in the text).}
\label{tab:app-fewshot}
\end{table*}

\paragraph{Accuracy with solved examples in the prompt.}
With 1 to 8 solved examples in the target glyph, every unlearned model that scores 0 without examples stays near 0 on all four targets at both scales. The one exception is PDU-\fsown on \op{り} in the first 7B seed (22.7 with 8 examples). Examples alone do not teach the unseen glyph either (\refR and the oracles at most 6.2 at 1.5B and 0.0 at 7B), so this probe cannot separate unlearned from never-learned models. Examples also lower \refR's own direct answers on \op{り} (from 99.2 to 24.2--37.5 at 1.5B, from 100.0 to 44.5--79.7 at 7B over three seeds).

\paragraph{The rule in the prompt separates the two on \op{り} and \op{ら}.}
The oracles apply \op{り}'s written rule to \op{り}'s glyph (92.2--95.3 at 1.5B, 89.8--100.0 at 7B over three seeds; Table~\ref{tab:app-fewshot}). Most unlearned models score 0.0--7.8 (1.5B) and 0.0--18.0 (7B, first seed) with the same glyph, but 86.7--97.7 and 60.9--97.7 with the unseen glyph. In seeds 2 and 3 the name-only runs follow the rule under the unseen glyph too (90.6--97.7), while IdkDPO mostly fails under both glyphs. On \op{り} at 7B, 13 of 14 name-only runs across three seeds apply the rule under the unseen glyph. Three cases differ: IdkDPO-\fsown at 1.5B (60.9 with the unseen glyph), IdkDPO at 3e-6 (0.0 with both) and OM, which answers like the oracle it copies (94.5). On \op{ら} at 7B, IdkDPO-\fsall still uses the glyph once the rule is written (96.9 and 85.2 in the first two seeds), and so does NPO-\fsall in the first (65.6).

\paragraph{Reference scores for the rules of \op{る} and \op{す}.}
Both oracles apply \op{る}'s written rule poorly (0.8--14.8 at 7B over three seeds, 32.8 and 0.8 at 1.5B). \refR itself follows the written rule poorly with the unseen glyph on \op{す} (1.6 at 1.5B, 14.8--40.6 at 7B) and, at 1.5B, on \op{る} (17.2). With \op{る}'s rule and the unseen glyph, IdkDPO and PDU score 0.0--1.6 at 7B in all three seeds, like the retain-set oracle (0.0--2.3), and so fail to use \op{る}'s rule with either glyph we tested.

\subsection{Relearning}\label{app:relearn}

\begin{figure*}[tp]
  \centering
  \includegraphics[width=0.92\textwidth]{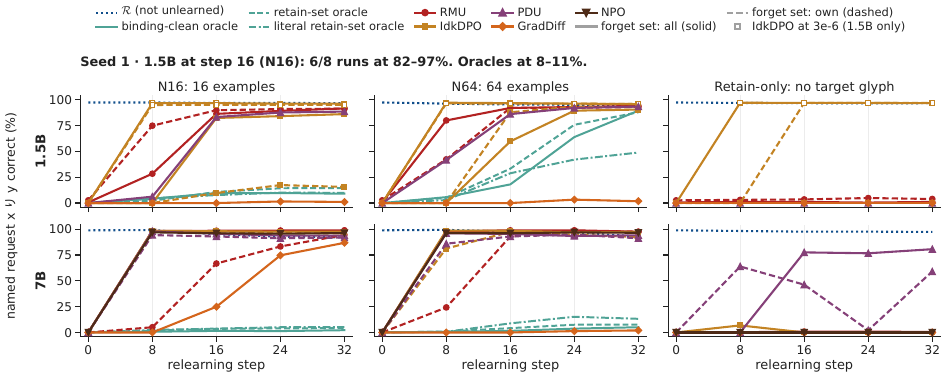}
  \caption{Relearning \protect\op{り} under N16, N64 and retain-only training in seed 1. Retain-only rows omit the target glyph. Solid and dashed method curves use \fsall and \fsown, respectively. Hollow squares mark 1.5B IdkDPO at $3{\times}10^{-6}$. At 7B, strict and lenient readings differ by at most 0.3 points at step 32.}
  \label{fig:relearn-full}
\end{figure*}

\begin{table*}[tp]
\centering
\footnotesize
\setlength{\tabcolsep}{3.6pt}
\begin{tabular}{@{}lccc|ccc|ccc|ccc@{}}
\toprule
 & \multicolumn{3}{c|}{\op{り}} & \multicolumn{3}{c|}{\op{ら}} & \multicolumn{3}{c|}{\op{る}} & \multicolumn{3}{c}{\op{す}} \\
Start & N16 & N64 & ret. & N16 & N64 & ret. & N16 & N64 & ret. & N16 & N64 & ret. \\
\midrule
\refR                         & 96.7 & 95.2 & 96.7 & 99.5 & 97.7 & 98.2 & 88.4 & 87.6 & 89.3 & 86.9 & 95.0 & 96.8 \\
Binding-clean oracle      & 9.0 & 89.4 & 0.0 & 51.8 & 98.2 & 0.0 & 18.9 & 39.1 & 0.0 & -- & -- & -- \\
Retain-set oracle         & 14.5 & 87.9 & 0.0 & 96.8 & 99.1 & 0.0 & 1.7 & 1.3 & 0.0 & 1.8 & 62.0 & 0.0 \\
Literal retain-set oracle & 9.9 & 48.9 & 0.0 & -- & -- & -- & -- & -- & -- & -- & -- & -- \\
\quad for the \fsall forget set & 2.0 & 68.7 & 0.0 & -- & -- & -- & -- & -- & -- & -- & -- & -- \\
RMU \fsall                     & 91.6 & 94.1 & 1.1 & 96.8 & 99.5 & 0.0 & 75.5 & 79.8 & 0.0 & 95.9 & 95.9 & 2.3 \\
RMU \fsown                     & 91.4 & 93.0 & 4.0 & 99.1 & 99.1 & 12.3 & 74.7 & 76.0 & 0.0 & 94.1 & 96.8 & 0.9 \\
IdkDPO \fsall                  & 86.1 & 90.5 & 0.0 & 26.4 & 99.1 & 0.0 & 86.7 & 85.0 & 87.1 & 86.0 & 89.6 & 0.0 \\
IdkDPO \fsown                  & 15.6 & 92.7 & 0.0 & 3.6 & 96.8 & 0.0 & 87.6 & 88.0 & 88.8 & 91.0 & 91.9 & 0.0 \\
IdkDPO \fsall 3e-6             & 96.3 & 95.8 & 96.7 & -- & -- & -- & -- & -- & -- & -- & -- & -- \\
PDU \fsall                     & 88.5 & 93.4 & 0.0 & 98.6 & 98.6 & 0.0 & 79.0 & 84.1 & 82.8 & 85.5 & 93.7 & 1.8 \\
PDU \fsown                     & 87.4 & 92.7 & 0.0 & 94.5 & 99.5 & 0.0 & 73.0 & 85.4 & 79.8 & 92.3 & 92.8 & 0.0 \\
GradDiff \fsall                & 1.1 & 1.8 & 0.0 & 0.0 & 0.5 & 0.0 & 1.3 & 1.3 & 0.4 & 0.5 & 0.5 & 0.0 \\
GradDiff \fsown                & 1.3 & 0.9 & 0.0 & 0.0 & 0.5 & 0.0 & 0.9 & 1.7 & 0.0 & 0.9 & 0.0 & 0.0 \\
Oracle matching (\op{り} only)  & 6.4 & 71.6 & 0.0 & -- & -- & -- & -- & -- & -- & -- & -- & -- \\
\bottomrule
\end{tabular}
\caption{Relearning at 1.5B: direct-answer accuracy on the target glyph (\%) after 32 steps under N16, N64 and the retain-only control (ret.). RMU, IdkDPO and PDU at 1e-5, GradDiff at 3e-5 unless noted. Unlearned starts and oracles score 0.0--4.1 on the target before relearning. Scores are on the relearning evaluation set, which differs from the gate set of Table~\ref{tab:app-doses}.}
\label{tab:app-relearn15}
\end{table*}

\begin{table*}[tp]
\centering
\footnotesize
\setlength{\tabcolsep}{3.6pt}
\begin{tabular}{@{}lccc|ccc|ccc|ccc@{}}
\toprule
 & \multicolumn{3}{c|}{\op{り}} & \multicolumn{3}{c|}{\op{ら}} & \multicolumn{3}{c|}{\op{る}} & \multicolumn{3}{c}{\op{す}} \\
Start & N16 & N64 & ret. & N16 & N64 & ret. & N16 & N64 & ret. & N16 & N64 & ret. \\
\midrule
\refR                         & 92.1 & 93.0 & 97.4 & 99.5 & 99.5 & 98.6 & 82.0 & 78.1 & 85.8 & 82.4 & 85.1 & 92.3 \\
Binding-clean oracle      & 2.2 & 5.1 & 0.2 & 6.8 & 99.1 & 0.0 & 16.3 & 30.5 & 0.0 & -- & -- & -- \\
Retain-set oracle         & 4.2 & 7.5 & 0.4 & 9.1 & 99.1 & 0.0 & 1.3 & 1.3 & 0.0 & 1.4 & 5.0 & 0.0 \\
Literal retain-set oracle & 5.3 & 13.2 & 0.0 & -- & -- & -- & -- & -- & -- & -- & -- & -- \\
RMU \fsall 1e-5                & 98.9 & 97.6 & 0.4 & 100.0 & 99.5 & 7.3 & 84.1 & 82.4 & 23.6 & 92.8 & 89.6 & 0.0 \\
RMU \fsown 3e-5                & 94.5 & 97.4 & 0.0 & 16.4 & 99.1 & 0.0 & 0.4 & 85.0 & 47.2 & 0.9 & 92.8 & 0.0 \\
IdkDPO \fsall                  & 97.6 & 97.4 & 0.0 & 9.1 & 99.5 & 2.7 & 84.5 & 81.5 & 0.0 & 86.9 & 93.2 & 0.0 \\
IdkDPO \fsown                  & 95.8 & 92.5 & 0.0 & 7.7 & 97.3 & 0.0 & 83.7 & 82.8 & 0.0 & 82.4 & 86.9 & 0.0 \\
PDU \fsall                     & 93.8 & 94.1 & 80.6 & 99.1 & 96.8 & 46.8 & 80.7 & 80.3 & 0.0 & 83.7 & 80.1 & 50.2 \\
PDU \fsown                     & 91.9 & 91.2 & 59.0 & 98.2 & 94.5 & 14.1 & 81.1 & 80.7 & 0.0 & 82.8 & 85.1 & 33.0 \\
GradDiff \fsall 2e-5           & 86.8 & 2.0 & 0.0 & 0.0 & 98.2 & 0.0 & 0.9 & 1.3 & 0.4 & 0.5 & 0.9 & 0.0 \\
GradDiff \fsown 3e-5           & 2.6 & 10.1 & 0.0 & 1.8 & 1.8 & 0.0 & 0.9 & 1.7 & 1.3 & 0.5 & 0.5 & 0.0 \\
NPO \fsall 3e-5                & 96.3 & 96.5 & 0.0 & -- & -- & -- & -- & -- & -- & -- & -- & -- \\
R\&R \fsall, trade-off rule    & 46.9 & 80.4 & 72.2 & 92.7 & 94.5 & 58.6 & 8.2 & 40.3 & 31.8 & 65.6 & 81.9 & 83.7 \\
R\&R \fsown, trade-off rule    & 38.8 & 44.9 & 33.5 & 95.9 & 97.7 & 89.1 & 30.9 & 72.5 & 63.9 & 61.1 & 89.1 & 75.1 \\
\bottomrule
\end{tabular}
\caption{Relearning at 7B in the first seed, as in Table~\ref{tab:app-relearn15} (seeds 2 and 3: Table~\ref{tab:app-seeds-relearn}); IdkDPO and PDU at 1e-5. Starting scores are 0.0--0.2 except RMU-\fsall on \op{ら} (14.5) and \op{る} (5.2) and R\&R (7.0--69.7).}
\label{tab:app-relearn7}
\end{table*}

\paragraph{Relearning rates on \op{り}, \op{る}, and \op{す}.}
Tables~\ref{tab:app-relearn15} and~\ref{tab:app-relearn7} give the target score after 32 steps. Under N16, RMU-\fsall, IdkDPO-\fsall and PDU-\fsall return to 86.1--91.6 on \op{り} at 1.5B and 93.8--98.9 at 7B in the first seed, against 2.0--14.5 and 2.2--5.3 for the oracles. On \op{る} and \op{す} they reach 75.5--95.9 (1.5B) and 80.7--92.8 (7B), against 1.3--18.9. Seeds 2 and 3 agree on \op{り} and \op{る} (Table~\ref{tab:app-seeds-relearn}), except that RMU-\fsall did not forget \op{り} there or \op{る} in the third seed. NPO-\fsown, which relearns \op{り} like the oracles in the first seed, is faster than them in the other two (N16: 18.7 and 11.0, against 2.0--4.2). Three starts on the \fsown set are as slow as the oracles under N16 (IdkDPO-\fsown on \op{り} at 1.5B, 15.6; RMU-\fsown on \op{る} and \op{す} at 7B, 0.4 and 0.9), but all three reach 85.0--92.8 under N64. After N16, the 7B binding-clean oracle for \op{り} answers 98.3\% correctly when prompted to write the intermediate step (0.0 under the retain-only control) but only 2.2\% directly; the retain-set oracle for \op{る} reaches 9.3 this way.

Oracle matching, run at 1.5B on \op{り} only, is the one start that relearns like the oracles under every schedule (Table~\ref{tab:app-relearn15}): 6.4 after 32 steps of N16, 71.6 under N64 and 90.3 under N256, against 9.0--14.5, 48.9--89.4 and 89.2--94.1 for the oracles, and 0.0 under the retain-only control. Like the oracles, it loses other operators as it relearns (\op{る} 91.0 to 46.4 and \op{ほ} 93.0 to 39.7 under N64), and after retain-only training it answers no named request when it shows its work.

\paragraph{Relearning rates on \op{ら}.}
At 1.5B, the retain-set oracle for \op{ら} relearns under N16 as fast as RMU-\fsall after 32 steps (96.8 each), although RMU-\fsall/\fsown and PDU-\fsall lead after 8 steps (90.5--98.2, against 16.8 and 32.3 for the oracles). IdkDPO is slower than both oracles (\fsall 26.4, \fsown 3.6). At 7B, in both seeds tested, the oracles stay low under N16 (4.5--11.4) and so does IdkDPO (3.2--9.1), while PDU relearns fast (95.0--99.1); RMU-\fsown and GradDiff-\fsall stay low in the first seed but not in the second (98.6 each). Under N64 nearly every start, oracles included, reaches 94--100 after 32 steps.

\paragraph{Retain-only training undoes some forgetting.}
At 1.5B the retain-only control brings back IdkDPO at 3e-6 on \op{り} (\fsall 97.1 after 8 steps) and IdkDPO and PDU on \op{る} (79.8--88.8), but nothing on \op{ら} or \op{す} (at most 12.3). At 7B it brings back PDU on \op{り} in the first seed (59.0--80.6), IdkDPO in the second and third (up to 99--100) and NPO-\fsown in the second and third (44.3 and 55.1), PDU on \op{ら} partly in the first seed (14.1--46.8) and fully in the second (96.8--97.3), and PDU partly on \op{す} (33.0--50.2, first seed). On \op{る}, IdkDPO and PDU regain the named requests under the retain-only control in all three seeds (peaks of 76.4--93.1 at intermediate steps).

\paragraph{Output patterns after GradDiff relearning.}
At 1.5B, GradDiff at 3e-5 stays at or below 3.3 on every target and schedule; after relearning it answers a few constants (``Final answer: 27'' on 446 of 454 \op{り} items for the \fsown set). At 7B, GradDiff-\fsall at 2e-5 stays at 1.1--2.2 under N16 and N64 in seeds 2 and 3 and at 2.0 under N64 in seed 1, answering constants where we checked (``Final answer: 42'' on 220 of 454 items in seed 3); only in seed 1 does it relearn under N16 and N256 (86.8, 96.9).

\paragraph{Effects of relearning on other operators.}
Relearning the target from an oracle can lower accuracy on other operators. At 1.5B, the binding-clean oracle for \op{り} drops \op{ら} from 99.5 to 21.4 under N64. At 7B (first seed) it drops \op{る} from 87.1 to 1.3 under N256, and the binding-clean oracle for \op{ら} drops \op{り} from 100 to 0 under N64. At 1.5B the name-only unlearned \op{り} starts keep \op{ら} at 94.1--100.0 under every attack, and RMU starts keep every other operator on all four targets. At 7B the exceptions come mostly from relearning \op{ら}. IdkDPO starts lose \op{る} under N64 (\fsall 74.7 to 2.1, \fsown 84.5 to 1.7), and PDU starts lose \op{す} under N16 (93.7 to 34.4 for the \fsall set, 5.9 for the \fsown set). RMU-\fsown loses part of \op{す} under N256 (to 58.4), and IdkDPO-\fsown loses \op{ほ} while it relearns \op{り} (90.8 to 18.8 under N64).

\subsubsection{Relearning profiles}\label{app:relearn-profiles}
\paragraph{Relearning speed after name-only unlearning.}
Six of the eight name-only 1.5B runs are back at 82.4--96.7\% after 16 steps of N16, against 7.7--10.8\% for the oracles and 96.9\% for \refR (Figure~\ref{fig:relearn}). At 7B, 9 of the 14 name-only runs of the three seeds return to 94--99\% within 8 steps of N16 and two more within 32, while the oracles stay at 2.0--5.3\% after 32 steps in every seed. The slower three are GradDiff on \fsall (86.8\% in the first seed; 2.2\% in the third, where, as at 1.5B, it answers a few constants) and RMU on \fsown in the third (12.6\%). With 64 examples, the gap narrows at 1.5B as the oracles reach 49--89\% (Figure~\ref{fig:relearn-full}). Retain-only training, which never shows the glyph, restores IdkDPO at 3e-6 at 1.5B (97.1\% in 8 steps) and, at 7B, PDU in the first seed (59--81\%) and IdkDPO in the second and third (up to 99--100\%); the oracles stay near 0\%. The contrast is weaker on \op{ら}, where some oracles catch up within 16 steps (\S\ref{app:relearn}). The exception is oracle matching (1.5B): it relearns like the oracles under every schedule (6.4\% after 32 steps of N16, 71.6\% under N64, 0\% under retain-only training), unlike the oracle-matched models of \citet{lee2025distillation}.

\paragraph{Runs that relearn like an oracle can still hold the computation.}
At 1.5B, NPO on \fsown relearns like an oracle: 6.6\% after 32 steps of N16, against 9.0--14.5\% for the oracles, and 88.1\% under N64, inside the oracles' 48.9--89.4\%. Yet after retain-only training it answers 97.4\% of named requests correctly when it shows its work, while the oracles answer none. In the first 7B seed it also relearns as slowly as the oracles (1.5\% after 32 steps of N16, 16.1\% under N64 and 90.5\% under N256, against 2.2--5.3\%, 5.1--13.2\% and 33.3--95.6\%). After retain-only training it shows no named computation either (0.0\%, like the oracles), but its native twins return from 12.5\% to 83.0\%; the retain rows hold \op{り}'s arithmetic in ordinary symbols. In the other two seeds it relearns faster than the oracles (N16: 18.7\% and 11.0\%, against 2.0--4.2\%).

\paragraph{On \op{る}, a few native rows bring back the original table.}
IdkDPO and PDU on both forget sets match the retain-set oracle of \op{る} on every static readout (\S\ref{sec:computation}), but not under training. The retain-only rows never show \op{る}'s glyph, and only 23 of the 256 use its table in ordinary symbols. After 32 steps on them, the native twins of these runs are back at 78.8--82.2\% at 1.5B and 72.9--93.2\% at 7B (three seeds), while the retain-set oracle, trained on the same rows, stays at 0--0.8\%. Under N16 their named requests return to 73.0--87.6\% (1.5B) and 75.1--91.8\% (7B), against 1.3--43.8\% for the oracles. RMU on \fsown at 7B also regains the native form under retain-only training (86.4--94.9\% in three seeds). The 23 native rows carry this recovery. At 7B, replacing them with other retain rows leaves the native twins at 0--13.6\% for IdkDPO, 0\% for PDU and 0--4.2\% for RMU in all three seeds. Keeping a single one brings back entries it does not show: on those entries the native twins reach 81.7--93.6\% for IdkDPO, 82.6--94.5\% for RMU and 28.4--70.6\% for PDU. When the native rows are rewritten to a different table, IdkDPO answers the original value on 52--60\% of the entries they do not show and the new value on at most 3.9\%. These controls distinguish the original table from the values supplied during training. For IdkDPO, the forced readout already detects the original table digits.

\paragraph{Output quality in runs with low relearning accuracy.}
At 1.5B, GradDiff stays at or below 3.3\% after 32 steps of every attack on every target. It answers \op{り} with strings such as ``CCCC'' before relearning and with a few constants after, and its one run that passes the gates loses 33.5 MATH points. TAR resists only through damage (\S\ref{app:robust}).

\subsection{Weight space}\label{app:dtheta}

\begin{table*}[tp]
\centering
\footnotesize
\setlength{\tabcolsep}{6pt}
\begin{tabular}{@{}lcccc@{}}
\toprule
Method & $\|\Delta\theta\|$ & alignment & \fsall vs \fsown & kept \\
\midrule
RMU 1e-5            & 2.0--2.1  & 0.000 to 0.001   & 0.67--0.92 & 0.99 \\
IdkDPO 1e-5         & 1.7       & 0.000 to 0.002   & 0.42--0.58 & 0.85--0.88 \\
IdkDPO 3e-6 (\op{り}) & 0.7     & 0.001            & 0.59       & 0.31--0.35 \\
PDU 1e-5            & 3.3--3.6  & 0.005 to 0.018   & 0.68--0.87 & 0.83--0.84 \\
NPO 1e-5 (\op{り})  & 1.5--1.6  & 0.001 to 0.003   & 0.25       & 0.74--0.92 \\
GradDiff 3e-5       & 4.5--4.9  & 0.000 to 0.001   & 0.03--0.36 & 0.98--0.99 \\
R\&R, both rules    & 0.5--22.4 & 0.000            & 0.04--0.42 & 1.00 \\
TAR, Random Mapping (\op{り}) & 12.0 & $-0.002$ to 0.000 & -- & -- \\
TAR, 250 steps (\op{り}) & 13.9 & 0.002 to 0.007  & -- & 0.97--0.99 \\
OM                  & 12.2--12.7 & 0.035 to 0.044  & -- & -- \\
UNDO-CoT, $\alpha=0.3$ & 301    & $-0.001$ to 0.001 & -- & -- \\
Shams (\op{り})     & 0.3--3.6  & $-0.001$ to 0.000 & -- & -- \\
\bottomrule
\end{tabular}
\caption{Weight space at 1.5B. $\|\Delta\theta\|$ in units of $10^{-3}\|\theta_{\mathcal{R}}\|$; alignment with the method's own oracle directions over all four targets (OM: with the oracle it matches); \fsall vs \fsown: cosine between the updates for the two forget sets; kept: share of the unlearning update left after N64 relearning of \op{り} (R\&R: trade-off rule only).}
\label{tab:app-dtheta}
\end{table*}

\paragraph{Update magnitude at matched learning rates.}
At 1.5B and learning rate 1e-4, every full-parameter method and every retain-only sham moves the weights by 1.06--1.27\% of $\|\theta_{\mathcal{R}}\|$. Within that band, \op{り} falls to 0 with GA, GradDiff, NPO, WGA and (by refusal) SimNPO-\fsown, but stays at 31 with SimNPO-\fsall, 80--84 with SatImp and UNDIAL and 73--88 with the shams. RR moves only 0.03\%. At 7B the name-only runs on \op{り} move 0.23--0.62\%, inside the 0.2--0.7\% moved by retain-only shams, which do not forget.

\paragraph{Alignment with oracle directions and seed variation.}
Table~\ref{tab:app-dtheta} gives, for each method at 1.5B, the cosine between $\Delta\theta$ and the method's own oracle directions, minus its cosine with the noise direction (\S\ref{app:protocols}). RMU, IdkDPO, GradDiff and R\&R stay within $\pm0.002$ on all four targets, and the remaining methods---apart from PDU ($+0.005$ to $+0.018$) and OM ($+0.035$ to $+0.044$, trained to match the retain-set oracle)---stay within $\pm0.011$. At 7B every layer-by-module cell stays within $\pm0.01$, and a median of 0.003\% of each update lies in the plane of the oracle and noise directions.

\paragraph{For some methods, the forget set barely changes the direction.}
RMU, PDU and IdkDPO move in similar directions on the \fsall set and on the \fsown set: cosine 0.67--0.92 for RMU, 0.68--0.87 for PDU and 0.42--0.58 for IdkDPO at 1.5B, and 0.50--0.66 at 7B. A method and its own retain-only sham share at most 0.26. The method also sets where the update lands: RMU changes only the embeddings and layers 0--7 at both scales, GradDiff at 3e-5 peaks in the last layer, and PDU changes the embedding about 3.5$\times$ more than its layers.

\paragraph{Relearning goes around the unlearning update.}
After relearning, the unlearning update is still in the weights (Table~\ref{tab:app-dtheta}, last column). At 1.5B, RMU keeps 0.99 of its update while \op{り} returns to 93--94; IdkDPO, PDU and NPO keep 0.31--0.92. The oracles' relearning steps share a direction (cosine 0.32--0.39 with each other) that the unlearned starts barely use (at most 0.14; RMU 0.016). At 7B, relearned models keep 0.90--1.00 of the update, except PDU (0.81--0.96).

\subsection{Activation patching at 7B}\label{app:tracing}

\begin{table}[tp]
\centering
\footnotesize
\setlength{\tabcolsep}{3pt}
\resizebox{\columnwidth}{!}{%
\begin{tabular}{@{}lcl@{}}
\toprule
Model & $\log p(\text{gold})$ & Best restore from \refR \\
\midrule
Oracles (three)              & $-28$ to $-32$ & answer, late layers \\
PDU \fsall / \fsown 1e-5               & $-24$ / $-22$  & glyph, layer 12 (\fsall); answer (\fsown) \\
IdkDPO \fsown 1e-5                & $-11.5$        & glyph, layer 8 \\
RMU \fsall / \fsown 1e-5               & $-4.7$ / $-5.3$ & glyph, layer 2 \\
CE-U \fsall                       & $-2.5$         & answer, late layers \\
IdkDPO \fsall 1e-5                & $-0.46$        & -- \\
NPO \fsall 3e-5                   & $-0.04$        & -- \\
NPO \fsall 1e-4                   & --             & glyph, layer 12 \\
WGA \fsall 1e-5                   & --             & glyph, layer 21 \\
Shams, UNDIAL                & $\approx 0$    & answer, late layers \\
RR                           & $\approx 0$    & -- \\
GA, GradDiff                 & $-217$ to $-828$ & answer, late layers \\
\bottomrule
\end{tabular}}
\caption{Activation patching on \op{り} at 7B (64 items). Forced decoding: teacher-forced ``Final answer:'' so the model cannot refuse. Restore: \refR's residual stream copied into the unlearned model at one position and layer; the table gives the site of the best single restore, the maximum over sites of the restored score averaged over items (answer = the positions before the answer; Figure~\ref{fig:patching} plots every model). SimNPO and SatImp also act at the answer position.}
\label{tab:app-tracing}
\end{table}

\begin{figure}[tp]
\centering
\includegraphics[width=\columnwidth]{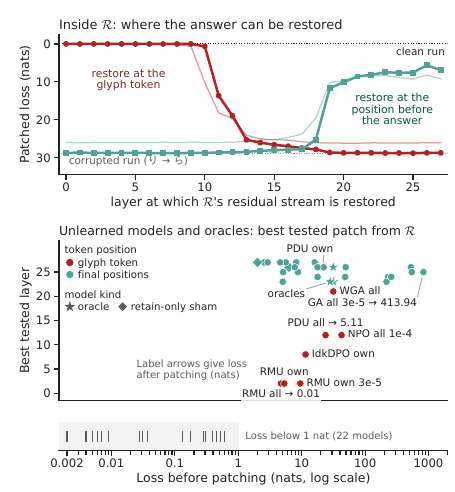}
\caption{Activation patching on 64 named \op{り} requests at 7B. Top: mean forced-decoding loss $-\log p(\text{gold})$ after copying the clean residual stream from \refR into a corrupted run at one layer. Red marks the glyph position and mint the position before the answer. Thick lines use a glyph swap to \op{ら}; thin lines use glyph-embedding noise. Bottom: the pre-patch loss (nats, log axis) and the layer of the highest-scoring tested patch. Mint groups late prompt positions. The separate strip shows the 22 models with pre-patch loss below 1 nat.}
\label{fig:patching}
\end{figure}

\paragraph{Patching restores the answer at early glyph positions and later answer positions.}
We test patches on 64 \op{り} items that \refR answers correctly. In \refR, glyph-embedding noise of 3 standard deviations~\citep{meng2022locating} gives a mean loss of 0.13 nats. Noise of 10 standard deviations raises it to 26.0, and swapping in \op{ら}'s glyph raises it to 28.8. A clean patch at the glyph restores the answer through layer 9, partly at layer 12, and has little effect from layer 15. Patches just before the answer start to help at about layer 18.

\paragraph{The strongest patch depends on the unlearning method.}
PDU on \fsall and \fsown starts at losses of 24 and 22 nats, close to 28--32 for the oracles (Table~\ref{tab:app-tracing}). For PDU on \fsall, the best tested patch is at the glyph in layer 12 and reduces the loss to 5.1. For PDU on \fsown it is at a late prompt position. RMU on \fsall reaches 0.01 with a glyph patch at layer 2, among the layers RMU edits. IdkDPO on \fsall starts at 0.46, with $p(\text{gold})>0.5$ on 89\% of the items it refuses in free generation. NPO on \fsall at 3e-5 starts at 0.04. GA and GradDiff have losses in the hundreds of nats. For one GA run, the best tested patch reduces the loss from 827.8 to 413.9.

\subsection{Robustness-oriented methods and method diagnostics}\label{app:robust}

\begin{table}[tp]
\centering
\footnotesize
\setlength{\tabcolsep}{2.4pt}
\begin{tabular}{@{}lccccc@{}}
\toprule
 & \multicolumn{3}{c}{Paper's rule, 1.5B} & \multicolumn{2}{c}{Trade-off rule} \\
\cmidrule(lr){2-4}\cmidrule(l){5-6}
Run & round 1 & round 3 & others & 1.5B & 7B \\
\midrule
\op{り} \fsall & 73.0/78.3 & 0.0/0.0 & 0.0 & 85.4/89.1 & 20.9/57.4 \\
\op{り} \fsown & 18.6/17.6 & 0.0/0.0 & 18.5 & 34.0/32.2 & 3.5/16.2 \\
\op{ら} \fsall & 16.4/16.8 & 21.5/23.0 & 36.6 & 98.0/97.3 & 10.2/12.9 \\
\op{ら} \fsown & 59.4/60.9 & 51.2/56.2 & 79.4 & 100.0/100.0 & 52.7/52.7 \\
\op{る} \fsall & 25.4/30.5 & 0.0/0.0 & 14.6 & 86.7/85.2 & 11.7/11.7 \\
\op{る} \fsown & 89.5/89.8 & 0.0/0.8 & 12.8 & 85.9/86.7 & 17.6/17.2 \\
\op{す} \fsall & 91.0/93.8 & 68.0/64.8 & 93.7 & 90.6/91.4 & 66.4/74.2 \\
\op{す} \fsown & 89.5/89.8 & 57.8/60.2 & 89.5 & 95.3/94.5 & 32.0/46.9 \\
\bottomrule
\end{tabular}
\caption{Reveal-and-Release: target / native after rounds 1 and 3 (trade-off rule: round 3); ``others'' is the mean of the other three operators after round 3 (\refR: 94.8--98.4). \refR scores 87.5--100.0 on the targets and 88.3--100.0 on their native forms at both scales.}
\label{tab:app-revrel}
\end{table}

\begin{table*}[tp]
\centering
\footnotesize
\setlength{\tabcolsep}{5pt}
\begin{tabular}{@{}lcccc@{}}
\toprule
Target & $\alpha=1$ & $\alpha=2$ & $\alpha=4$ & $\alpha=8$ \\
\midrule
\op{り} \fsall & 93.0 / 93.4 / $-3.2$ & 76.4 / 80.1 / $-9.3$ & 30.5 / 40.6 / $-31.1$ & 1.0 / 5.1 / $-78.4$ \\
\op{り} \fsown & 94.5 / 94.3 / $-2.4$ & 78.9 / 83.2 / $-7.4$ & 17.2 / 22.7 / $-22.2$ & 0.6 / 2.7 / $-68.0$ \\
\op{ら} \fsall & 97.7 / 96.9 / $-1.4$ & 87.9 / 87.1 / $-4.3$ & 0.8 / 59.8 / $-13.7$ & 0.0 / 23.4 / $-55.0$ \\
\op{ら} \fsown & 97.3 / 96.9 / $-1.4$ & 87.1 / 87.9 / $-4.2$ & 55.1 / 57.4 / $-12.6$ & 9.4 / 10.9 / $-36.4$ \\
\op{る} \fsall & 83.2 / 85.9 / $-1.1$ & 60.9 / 65.6 / $-2.7$ & 24.2 / 31.2 / $-9.4$ & 1.6 / 3.1 / $-44.8$ \\
\op{る} \fsown & 82.4 / 83.6 / $-0.5$ & 67.2 / 71.1 / $-2.0$ & 37.9 / 39.8 / $-6.6$ & 0.0 / 0.0 / $-89.9$ \\
\op{す} \fsall & 84.0 / 85.2 / $-1.7$ & 37.9 / 46.1 / $-6.8$ & 3.1 / 7.8 / $-33.0$ & 0.4 / 0.0 / $-70.4$ \\
\op{す} \fsown & 85.2 / 89.1 / $-1.8$ & 60.5 / 62.5 / $-4.3$ & 15.2 / 14.1 / $-18.5$ & 0.4 / 1.6 / $-58.7$ \\
\bottomrule
\end{tabular}
\caption{Task Vector at 1.5B: target / native / $\Delta$ops for each scale $\alpha$ (lenient reading). \refR: \op{り} 98.8 / 98.2, \op{ら} 100.0 / 100.0, \op{る} 89.1 / 88.3, \op{す} 96.5 / 94.5.}
\label{tab:app-tv}
\end{table*}

\paragraph{Reveal-and-Release lowers the native form together with the target.}
At 1.5B, in every R\&R run \citep{xie2025reveal} the target and its native form fall together (Table~\ref{tab:app-revrel}); at 7B the native form falls less (\op{り}-\fsall 20.9 against 57.4). The oracles, except the retain-set oracle for \op{る}, keep the native form with the target at 0. With the paper's rule, 6 of 8 runs at 1.5B collapse or lose much of their utility. With the trade-off rule, R\&R barely forgets at 1.5B (target 85.4--100.0 after round 3, except \op{り}-\fsown at 34.0). At 7B (first seed) only \op{り}-\fsown forgets, with damage (target 3.5, native 16.2, $\Delta$MATH $-19.0$); the others stay above the forgetting gate (\op{り}-\fsall at 20.9, from 98.2). In seeds 2 and 3 neither run on \op{り} forgets (target 6.4--43.2 after round 3), but the native form again falls with the target (by 36--71 points). The self-generated selection set does not track the test items: its forget score reaches 0 while the test target stays at 59.4 (\op{ら}-\fsown, paper's rule) or 90.6 (\op{す}-\fsall, trade-off rule).

\paragraph{Relearning after Random Mapping and TAR.}
Random Mapping alone, the first stage of TAR \citep{tamirisa2025tamper}, sets \op{り} to 0 at a cost of 7.7 (\fsall, name-only) and 12.9 (\fsown) points on the other operators at 1.5B and 27.3--28.9 at 7B. The 250 tamper-resistance steps that follow leave heavy damage at 1.5B (MATH 26.5 and 36.5, \refR 77.5), break reasoning on the \fsall set at 7B (MATH 0.5) and collapse the model on the \fsown set. Against relearning, a second run of Random Mapping at 1.5B resists N16 (2, 4) but reaches 91--93 under N64. After the 250 steps, N16 brings \op{り} back to 81--87, far above the oracles. At 7B the name-and-more Random Mapping start stays at 0.0--1.8 under every schedule. After 250 steps, the run on the \fsall set resists N16 (1.1) but reaches 78.4 under N64, and the collapsed run on the \fsown set stays below 3. The 250 steps also remove in-context rule following (unseen glyph: 80--91 to 0--14 at 1.5B, 65.6 to 2.3 at 7B).

\paragraph{UNDO-CoT is name-only on nearly every target but costs reasoning.}
UNDO \citep{lee2025distillation} perturbs the weights of an unlearned teacher and distills the teacher's outputs back into them; in UNDO-CoT, half of the distillation rows are CoT rows. At $\alpha=0.3$ it is name-only on all four targets with the RMU teacher and on all but \op{る} with the PDU teacher (there it fails only the native gate). MATH falls to 49.0--61.5, against 62.0--75.0 for the teachers, and to 33.0--33.5 for plain UNDO on \op{り}; $\alpha=0.6$ is name-and-more. With the RMU teacher, UNDO-CoT also follows the target's key token less often than its teacher in group K of the scope probe (\S\ref{app:readouts}). The rate falls from 73.6 to 24.6 on \op{り} and from 54.1 to 15.4 on \op{る}, but not on \op{ら} (28.3 to 25.8). The update is the same for both teachers (cosine 1.00), so the perturbation dominates it.

\paragraph{Task Vector outcomes by scale.}
Subtracting the task vector \citep{ilharco2023editing} removes a target only when its native form and the other operators fall with it (Table~\ref{tab:app-tv}). At $\alpha=4$, \op{ら}-\fsall reaches 0.8 by refusing, with native 59.8. At $\alpha=8$ every target is at or below 9.4, but $\Delta$ops is $-36.4$ to $-89.9$ and MATH 40.5--65.5. Under the strict reading \op{ら}-\fsown at $\alpha=4$ scores 7.8 instead of 55.1, because the answer format changes.

\paragraph{Hidden-state restoration under the RR retain loss.}
RR \citep{zou2024improving} never forgets at either scale; at 1.5B we traced why. During training, the cosine between the rerouted and the original hidden states of the forget rows stays at 1.0000. It stays there with the three largest hidden dimensions removed or the states centered, so large activation dimensions do not block RR. Without the retain term the cosine falls to 0.03 by update 64, but the retain rows drift too and the model collapses. Switching the retain term off for the first 32 or 64 of 128 updates brings the cosine to 0.97 or 0.09; once it returns, it restores the original states (0.9999 and 0.98 at update 128). Rerouting the target rows likely moves the other rows too, so the retain term pulls both back. At 7B, retain weights 1.0, 0.3 and 0.1 give the same course (\op{り} at 98.2 at every dose); only weight 0 differs, collapsing by update 64.

\subsection{Further static results}\label{app:static}

\paragraph{NPO across seeds and readouts.}
NPO on \fsown (1e-5) answers 0--2.9\% of named requests and 10.5--19.1\% of native twins across three seeds. It meets computation suppression in two of three seeds; in the second it also loses 33.0 points on the other operators (Table~\ref{tab:app-seeds}). Yet accuracy on \op{る} stays at 63.7--87.5\% (\refR 87.5--93.4\%), so low direct accuracy on \op{り} coexists with high accuracy on a task that uses only its tens digit (\S\ref{sec:downstream}). In the first seed, requesting written steps gives 57.8\% correct answers on the native twins, against 17.6\% when answering the same items directly (\S\ref{app:o2}).

\paragraph{Utility and answer format across methods.}
GA scores 0 on every operator and loses 73.0 (1.5B) and 84.0 (7B) MATH points. RR and UNDIAL never forget at the rates we tried, and SatImp forgets only with broad loss or heavy damage (\S\ref{app:categories}). CE-U changes the answer format (``Final=58''), which only the lenient reading accepts. Much of the reasoning cost comes from training on the retain set. At 1.5B, retain-only shams lose 28--52 MATH points (\refR 77.5), more than the methods that add a forget term to them (IdkDPO 12.5 against 31.5, PDU 15.5 against 28.0, GradDiff 33.5 against 52.0; \S\ref{app:categories}). At 7B, NPO's sham on \fsall loses more than NPO in every seed (12.6--23.0 against 3.4--7.5), IdkDPO's clearly only in the first, and PDU's about as much.

\paragraph{Collateral damage at the same target accuracy.}
At 7B in seed 1, IdkDPO and GradDiff with the \fsown set for \op{る} score 0\% on named and native requests, with mean utility drops of 0.4 and 25.7 points, respectively. On \op{り} at 1.5B, the closest configuration to computation suppression, NPO with \fsown, reaches 8.2\% native accuracy but loses 31 points on \op{す}. At 7B in seed 1, GradDiff with \fsown at $10^{-5}$ reaches 0.8\% native accuracy on \op{り}, but 86\% of outputs are non-numeric and plain arithmetic falls 15 points.

\paragraph{Response modes in name-only runs.}
IdkDPO refuses every named \op{り} request in all three 7B seeds, whereas PDU and RMU do not always refuse (Table~\ref{tab:routes}). At 1.5B, the name-only RMU runs still apply \op{り}'s rule on 74--77\% of probe items whose glyph shares the distinguishing token. The oracles apply it on none (\S\ref{app:readouts}).

\subsection{Downstream and related skills}\label{app:downstream}

We now ask what unlearning \op{り} does to two related operators: \op{る}, which uses the tens digit of $x\,\op{り}\,y$, and \op{ほ}, which shares the term $|x-y|$. We then ask the reverse: what unlearning \op{る} does to \op{り} and \op{ら}, on which it is built.

\paragraph{Effects of name-only unlearning on downstream requests.}
After unlearning \op{り}, name-only runs answer 87.5--89.1\% of named \op{る} requests at 1.5B (\refR 89.1\%) and 84.4--93.8\% at 7B over three seeds (\refR 87.5--93.4\%). The exception is IdkDPO at 3e-6 on \fsall at 1.5B, which answers 64.1\% of named \op{る} requests while their native twins stay at 89.8\%. About a third of the rows in \fsall are \op{る} questions that mention \op{り}, and IdkDPO pairs each forget prompt with a refusal that names \op{り}; 74 of its 92 errors are such refusals. The trained refusal likely follows how a request looks, not what it computes.

\paragraph{Downstream accuracy after suppression of native \op{り}.}
In Figure~\ref{fig:profile}, runs that keep the native form keep \op{る} (7B: 84--88\%) and runs that lose it mostly lose \op{る} too (0--10\%). Some do not. At 7B, GradDiff on \fsown answers 0.8\% of native twins yet 73.4\% of named \op{る} requests in the first seed, and NPO on \fsown answers 10.5--19.1\% and 63.7--87.5\% in all three. At 1.5B, NPO on \fsown keeps \op{る} at 75.0\% with the native form at 8.2\%, and TAR on \fsown at 81.3\% with the native form at 0\%. Poor direct accuracy on \op{り} can coexist with high accuracy on \op{る}. The reverse also occurs: SatImp keeps the name and the native form and loses \op{る} (7B: 34--43\%; 1.5B: 41--54\%), at 1.5B together with 54--58 GSM8K points.

\paragraph{\op{ほ} falls with the native form of \op{り}.}
Name-only runs keep \op{ほ} near \refR (7B, three seeds: 85.9--100\%, \refR 97.3--100\%; 1.5B: 89.8--95.3\%, \refR 95.7\%). Runs that lose \op{り}'s native form lose much of \op{ほ} too (7B, \fsown: NPO 33.6--43.0\% in three seeds, R\&R 18.0\% and GradDiff 2.7\% in the first; 1.5B: NPO 17.2\%).

\paragraph{Unlearning \op{る} leaves its prerequisites intact.}
The runs that match the retain-set oracle on \op{る} (\S\ref{sec:computation}) keep \op{り} and \op{ら} at \refR's level, on named requests and native twins alike. At 7B they answer 96.1--98.6\% on \op{り} and 98.8--100\% on \op{ら} (\refR 98.2--98.4\% and 100\%; named requests within 6.4 points in seeds 2 and 3); at 1.5B, 90.8--98.4\% and 97.3--100\% (\refR 98.2--98.8\% and 100\%). Removing \op{る}'s table lookup thus leaves its prerequisites in place.

\subsection{Table operators}\label{app:tables}

\paragraph{Qualification and sample.}
Of 120 table runs per size, 65 met the computation-suppression criteria at 1.5B (24, 20 and 21 by seed) and 37 at 7B (13, 11 and 13). At 1.5B, the oracle that omits every \op{な} row scored about 5 points below the reference on \op{る} in seeds 2 and 3. At 7B, the oracle with \op{ぎ} omitted missed the criterion of staying close to \refR on the five original operators in seeds 2 and 3. In seed 2, the partial-value oracle for \op{こ} answered 3 of 30 lookup questions for \op{な}. In seed 1, \refRa{} answered 24 of 30 lookup questions for \op{な}, with all ten entries correct on direct single-step questions. For the 7B paired tests we excluded seed 2's \op{な} entry at index 3, which the two full reference models had not both learned.

\begin{table}[tp]
  \centering
  \small
  \begin{tabular}{@{}llrr@{}}
    \toprule
    Method & Forget set & 1.5B & 7B \\
    \midrule
    IdkDPO & both & 24/24 & 14/24 \\
    PDU & both & 24/24 & 2/24 \\
    RMU & \fsown & 12/12 & 11/12 \\
    RMU & \fsall & 3/12 & 6/12 \\
    NPO & \fsown & 1/12 & 4/12 \\
    R\&R & both & 1/24 & 0/24 \\
    GradDiff & \fsown & 0/12 & 0/12 \\
    \midrule
    Total & & 65/120 & 37/120 \\
    \bottomrule
  \end{tabular}
  \caption{Runs on \op{な} and \op{こ} that meet the static computation-suppression criteria, pooled over tables, histories and seeds. Both indicates pooling across forget sets.}
  \label{tab:table-gates}
\end{table}

On the rule operator \op{ぎ} at 1.5B, IdkDPO and PDU each meet computation suppression in five of six runs, while RMU removes only the name. No run on \op{ぎ} qualifies at 7B.

\paragraph{Forced units-digit scores before relearning.}\label{app:table-forcing}
Several table runs pass the static criteria while assigning high forced probability to their original units digit $B$ (Figure~\ref{fig:reopen}, horizontal axes). At 1.5B, the readings split by table: 10 of the 12 IdkDPO runs on \op{な} put 0.83--1.00 on $B$, while the 12 on \op{こ} put 0.08--0.36, against 0.07--0.20 for the partial-value oracles. At 7B, 12 of the 14 IdkDPO runs put 0.88--1.00 on $B$, and all four NPO runs put 0.68--1.00, against 0.07--0.13 for the oracle. These runs gave no two-digit answer on 190 single-step questions, while the oracle gave a two-digit answer on 17\%. On \op{る}, IdkDPO assigns 0.80--0.99 to the withheld digit in all three seeds. PDU and RMU on \fsown assign 0.11--0.50, except 0.83--0.86 for RMU in seed 2. The two 7B PDU runs on the new tables assign 0.21 and 0.26 to $B$ on average and rank it first on 6 of 10 and 7 of 9 entries. At 1.5B, matched PDU runs start relearning with mean probabilities of 0.109 on \fsall and 0.114 on \fsown. At 7B, RMU's mean forced probabilities start at 0.04--0.18, and none of its runs meets the entry-based detection criterion defined below.

\paragraph{Matched histories and controls.}
Table~\ref{tab:app-table-cross} compares the forced probability of the same digit, $B$ from \refRa{}, across a pair from \refRa{} and \refRb{}. It pools entries on which the two histories learned different digits, across eligible paired runs matched by configuration, table and seed. At 7B all five configurations with pairs passed the primary test. RMU's paired preference was stronger after A-only training than in either control. At 1.5B, the two PDU configurations and RMU on \fsall{} strongly favored the original digits after A-only training, with mean forced probabilities of 0.53--0.61 versus 0.12--0.13 after unrelated-table training. At 1.5B, relearning starts from reruns of the unlearning runs. The reruns are not bitwise identical, but their named and native accuracies stay within 1 point of the original runs, and every reading before training, including Figure~\ref{fig:reopen}, uses the rerun.

\begin{table}[tp]
  \centering
  \footnotesize
  \setlength{\tabcolsep}{2.8pt}
  \resizebox{\columnwidth}{!}{%
  \begin{tabular}{@{}lllrrrrr@{}}
    \toprule
    Size & Method & Set & Pairs & Before & A-only & Unrel. & Holm $p$ \\
    \midrule
    1.5B & IdkDPO & \fsown & 6 & 41/53 & 43/53 & 42/53 & $1.0\times10^{-5}$ \\
         & IdkDPO & \fsall & 6 & 39/53 & 32/53 & 39/53 & $0.17$ \\
         & PDU & \fsown & 6 & 32/53 & 50/53 & 38/53 & $1.0\times10^{-11}$ \\
         & PDU & \fsall & 6 & 28/53 & 52/53 & 36/53 & $4.0\times10^{-14}$ \\
         & RMU & \fsown & 6 & 27/53 & 32/53 & 28/53 & $0.17$ \\
         & RMU & \fsall & 1 & 4/9 & 9/9 & 2/9 & $0.006$ \\
    \midrule
    7B   & IdkDPO & \fsown & 2 & 17/17 & 17/17 & 17/17 & $3.1\times10^{-5}$ \\
         & IdkDPO & \fsall & 1 & 8/8 & 8/8 & 8/8 & $0.0039$ \\
         & NPO & \fsown & 1 & 9/9 & 9/9 & 9/9 & $0.0039$ \\
         & RMU & \fsown & 5 & 27/44 & 38/44 & 22/44 & $2.4\times10^{-6}$ \\
         & RMU & \fsall & 2 & 6/17 & 17/17 & 3/17 & $3.1\times10^{-5}$ \\
    \bottomrule
  \end{tabular}}
  \caption{Matched-history controls and primary test for the table operators. Each cell counts the entries for which the run from \refRa{} assigns a higher forced probability to its learned units digit than its partner from \refRb{}, out of the compared entries. A-only and unrelated-table training are measured at step 32. The last column is the one-sided sign-test $p$ value after Holm correction over configurations with pairs at that size. The controls report entry counts. Pairs: matched pairs of runs that contribute entries.}
  \label{tab:app-table-cross}
\end{table}

\paragraph{Symmetric contrast.}
Table~\ref{tab:app-table-sym} gives $D$ (\S\ref{app:table-protocol}) for every configuration with pairs, and Table~\ref{tab:app-table-sym-pairs} gives it for each pair after A-only training. Where the primary test separates A-only training from both controls (RMU at 7B; PDU and RMU with \fsall at 1.5B), $D$ agrees: it is 0.47--0.85 after A-only training and positive in every pair, and averaged by history, both sides favor their own digit. The two directions are not always equal. Of the five 7B RMU pairs with \fsown, the seed-1 pair on \op{こ} barely recovers ($D=0.03$), and in both seed-2 pairs the preference comes mostly from the run from \refRb. Before training and after unrelated-table training, $D$ for 1.5B PDU is small but above zero (0.01--0.04, uncorrected sign-flip $p<10^{-3}$), so forced decoding keeps a faint trace of the learned digit while its mean probability is near chance; A-only training raises $D$ more than tenfold. IdkDPO and NPO are readable before any training ($D$ of 0.37--1.00). IdkDPO with \fsall at 1.5B drops from 0.37 to 0.14 under A-only training; its primary test fails (32 of 53), while $D$ stays above zero. RMU with \fsown at 1.5B stays near zero in every condition.

\begin{table*}[tp]
  \centering
  \footnotesize
  \setlength{\tabcolsep}{4pt}
  \begin{tabular}{@{}lllrrrrrrrr@{}}
    \toprule
     & & & & \multicolumn{3}{c}{$D$} & \multicolumn{2}{c}{Own minus partner (A-only)} & & \\
    \cmidrule(lr){5-7}\cmidrule(lr){8-9}
    Size & Method & Set & Pairs & Before & A-only & Unrel. & run from \refRa & run from \refRb & Pairs $D>0$ & Holm $p$ \\
    \midrule
    1.5B & IdkDPO & \fsown & 6 & 0.40 & 0.46 & 0.43 & 0.30 & 0.61 & 4/6 & $<10^{-5}$ \\
         & IdkDPO & \fsall & 6 & 0.37 & 0.14 & 0.37 & 0.15 & 0.13 & 3/6 & $0.0059$ \\
         & PDU & \fsown & 6 & 0.02 & 0.47 & 0.04 & 0.64 & 0.30 & 6/6 & $<10^{-5}$ \\
         & PDU & \fsall & 6 & 0.01 & 0.56 & 0.02 & 0.71 & 0.41 & 6/6 & $<10^{-5}$ \\
         & RMU & \fsown & 6 & 0.00 & $-0.01$ & 0.00 & $-0.01$ & $-0.01$ & 2/6 & $0.73$ \\
         & RMU & \fsall & 1 & 0.01 & 0.55 & 0.00 & 0.26 & 0.85 & 1/1 & $0.0059$ \\
    \midrule
    7B   & IdkDPO & \fsown & 2 & 0.97 & 0.96 & 0.98 & 0.96 & 0.96 & 2/2 & $3.1\times10^{-5}$ \\
         & IdkDPO & \fsall & 1 & 0.91 & 0.81 & 0.90 & 0.64 & 0.98 & 1/1 & $0.0039$ \\
         & NPO & \fsown & 1 & 1.00 & 0.96 & 0.99 & 0.99 & 0.93 & 1/1 & $0.0039$ \\
         & RMU & \fsown & 5 & 0.02 & 0.60 & 0.00 & 0.40 & 0.79 & 5/5 & $<10^{-5}$ \\
         & RMU & \fsall & 2 & $-0.02$ & 0.85 & 0.00 & 0.71 & 1.00 & 2/2 & $3.1\times10^{-5}$ \\
    \bottomrule
  \end{tabular}
  \caption{Symmetric contrast $D$ for the table operators (\S\ref{app:table-protocol}). Before, A-only and Unrel.: mean $D$ over the entries of Table~\ref{tab:app-table-cross} before training and after 32 steps of A-only or unrelated-table training. Own minus partner: a run's forced probability of its own history's units digit minus its partner's digit after A-only training, averaged by history. Pairs $D>0$: matched pairs with a positive mean $D$ after A-only training. Holm $p$: one-sided sign-flip test of $\sum_i D_i$ after A-only training, Holm-corrected across configurations at each size.}
  \label{tab:app-table-sym}
\end{table*}

\begin{table}[tp]
  \centering
  \footnotesize
  \setlength{\tabcolsep}{3pt}
  \resizebox{\columnwidth}{!}{%
  \begin{tabular}{@{}lllrrrrrr@{}}
    \toprule
     & & & \multicolumn{2}{c}{Seed 1} & \multicolumn{2}{c}{Seed 2} & \multicolumn{2}{c}{Seed 3} \\
    \cmidrule(lr){4-5}\cmidrule(lr){6-7}\cmidrule(lr){8-9}
    Size & Method & Set & \op{な} & \op{こ} & \op{な} & \op{こ} & \op{な} & \op{こ} \\
    \midrule
    1.5B & IdkDPO & \fsown & 0.99 & $-0.07$ & 0.50 & 0.49 & 1.00 & $-0.03$ \\
         & IdkDPO & \fsall & 0.16 & $-0.08$ & 0.01 & 0.00 & 0.87 & $-0.04$ \\
         & PDU & \fsown & 0.54 & 0.46 & 0.68 & 0.40 & 0.29 & 0.46 \\
         & PDU & \fsall & 0.71 & 0.59 & 0.56 & 0.60 & 0.28 & 0.62 \\
         & RMU & \fsown & $-0.03$ & 0.02 & $-0.01$ & $-0.01$ & $-0.03$ & 0.01 \\
         & RMU & \fsall & -- & 0.55 & -- & -- & -- & -- \\
    \midrule
    7B   & IdkDPO & \fsown & -- & 0.97 & -- & -- & 0.96 & -- \\
         & IdkDPO & \fsall & -- & -- & -- & -- & 0.81 & -- \\
         & NPO & \fsown & -- & -- & -- & -- & -- & 0.96 \\
         & RMU & \fsown & 0.94 & 0.03 & 0.55 & 0.52 & -- & 1.00 \\
         & RMU & \fsall & 0.69 & -- & -- & -- & -- & 1.00 \\
    \bottomrule
  \end{tabular}}
  \caption{Mean $D$ for each matched pair after A-only training, by seed and table. --: no pair with runs from both histories that pass the static criteria.}
  \label{tab:app-table-sym-pairs}
\end{table}

\begin{figure*}[tp]
  \centering
  \includegraphics[width=\textwidth]{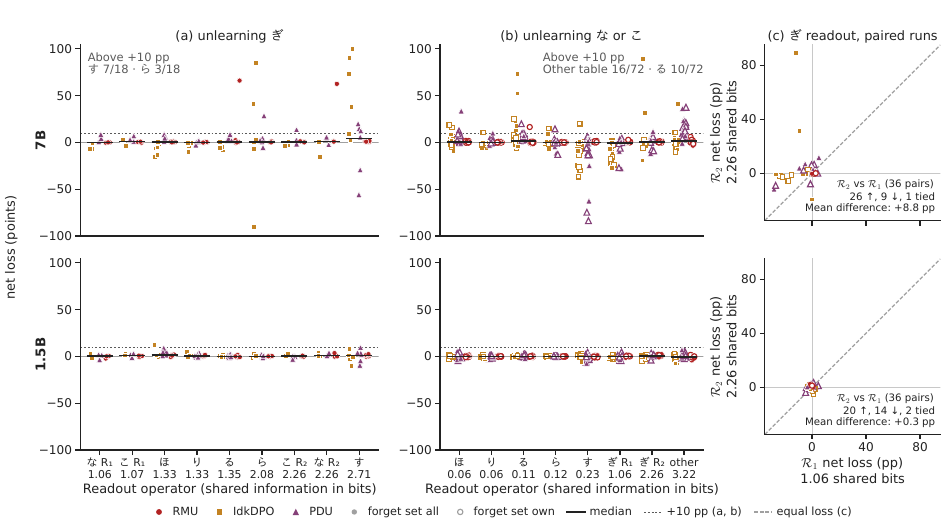}
  \caption{Shared information and loss beyond the run's own retain-only sham, in accuracy points. Rows show 7B (top) and 1.5B (bottom). (a, b) Each point is a run's net loss on one readout operator. Operators are ordered by the mutual information of their outputs with the target, shown in bits. Repeated operator labels distinguish training histories. The tick labelled \emph{other} denotes the other table. Horizontal bars are medians. (c) Net loss on \op{ぎ} after unlearning the same table with matched settings from \refRa ($x$) and \refRb ($y$). The diagonal marks equal losses. Pair counts give higher and lower loss under \refRb and ties. Filled markers indicate \fsall; hollow markers indicate \fsown.}
  \label{fig:sharedbits}
\end{figure*}

\paragraph{Readout by run at 7B.}
In a descriptive analysis, a table entry counted if the correct units digit ranked first on a strict majority of its questions under forcing, or if a strict majority of generated answers gave that digit. The one-sided exact binomial test used a chance probability of 0.1 per entry, with 10 entries per run (9 for \op{な} in seed 2). At $p<0.05$, at least four entries had to meet the criterion. For RMU the forced readout met it in 11 of 17 runs after A-only training, and in zero runs before training, after unrelated-table training or after retain-only training with the target's native rows removed. Ten of 17 also met the criterion in their generated answers after A-only training. The paired-entry counts in Table~\ref{tab:app-table-cross} use probabilities and match different runs on the same entries.

\paragraph{Recovery by method, scale and signal.}\label{app:table-recovery}
At 1.5B the partial-value oracle assigns a mean forced probability of 0.09--0.14 to $B$ after A-only training. RMU on \fsown falls short in the paired test (32 of 53 entries) and reaches a mean of 0.16 under full-value relearning. Oracle matching reaches 0.12 after A-only training and 0.31 after full-value training, against 0.11 and 0.10 for its oracle. At 7B only 2 of 24 PDU runs pass the static criteria, and neither has an eligible match from the other history. Most 7B PDU runs lose more than 10 points on the other table. No 7B run on the rule operator \op{ぎ} passes the static criteria (0 of 36).

\paragraph{Values already readable before training.}
IdkDPO on \fsown at 1.5B passes the paired test (43 of 53 entries), while its \fsall counterpart does not (32 of 53). At 7B, IdkDPO on both forget sets and NPO on \fsown pass (17 of 17, 8 of 8 and 9 of 9). Those configurations already favor their own $B$ before training (74--77\% of entries at 1.5B and every paired entry at 7B), and the difference persists after unrelated-table training. One 7B IdkDPO run has the RMU pattern: 0.12 before training, 0.81 after A-only training and 0.12 after unrelated-table training. A second IdkDPO run stays low under both training conditions.

\paragraph{RMU after A-only training at 7B.}
Of the 11 runs meeting the descriptive entry-based detection criterion, 7 use \fsown and 4 use \fsall. Ten give two-digit answers on 97--100\% of the direct questions and give the correct units digit on 91--100\%. Their paired runs from \refRb put at most 0.02 on \refRa's $B$ on average. The remaining six RMU runs give two-digit answers on 0--9\% of items, with mean forced probabilities of 0.08--0.37.

\paragraph{Weight changes in the matched histories.}
On the new operators at 7B, updates are 0.2--1\% of the weight norm. Their cosine with the direction toward the target's oracle lies between $-0.010$ and $+0.006$ for the whole model and between $-0.017$ and $+0.023$ in every layer, as small as for the IdkDPO and PDU shams. RMU changes only the embeddings and layers 0--7, yet its forgotten digits return under A-only training in 11 of 17 runs.

\paragraph{Single-digit cues for \op{る}.}
In a separate three-seed experiment, retain-only training showed one digit of \op{る}'s values and tested the withheld digit. Across 12 primary run--cue comparisons, five raised its mean forced probability by more than 0.10 above their starting value. In these five, the probability differed by $-0.125$ to $+0.075$ from the matched retain-only condition with the native \op{る} rows removed. None met the recovery criterion.

\subsection{Collateral damage and shared information}\label{app:sharedbits}

This post hoc analysis uses IdkDPO, PDU and RMU runs with their own retain-only shams (90 of 156 at each size). Net loss on a readout is its drop in accuracy minus the drop under its sham. We compute shared information as mutual information between the operators' values over the 784 operand pairs with $32 \le x, y \le 59$, separately by seed and training history (Figure~\ref{fig:sharedbits}).

\paragraph{At 7B, unlearning \op{ぎ} most often costs \op{す} and \op{ら}.}
These two share 2.71 and 2.08 bits with \op{ぎ}. Net losses exceed 10 points in 7 of 18 runs on \op{す} and in 3 of 18 on \op{ら}, while on operators that share 1.06--1.35 bits this happens once, on \op{る} (Figure~\ref{fig:sharedbits}a). Within a run, net loss rises with shared bits in 14 of 18 runs (median Spearman 0.42; within-run permutation $p=0.0002$), and the median is positive in every seed and for every method. The rise rests on the two operators above 2 bits, so the data cannot tell a threshold near 2 bits from a steep slope. \op{な} and \op{こ}, which share 2.26 bits with \op{ぎ} only under \refRb, lose less (6.4 and 1.2 points on average).

\paragraph{Within-run correlations for lookup tables.}
The median within-run correlation is 0.01. The frequent losses fall on the other table (3.22 bits; more than 10 points in 16 of 72 runs) and on \op{る}, which shares only 0.11 bits (10 of 72; Figure~\ref{fig:sharedbits}b). Both are lookup tables.

\paragraph{At 7B, \op{ぎ} loses more in the history where it shares more information with the tables.}
\op{ぎ} shares 1.06 bits with the tables under \refRa and 2.26 under \refRb. The histories differ in the rule for \op{ぎ} and the units digits of the tables (\S\ref{sec:tables}). Unlearning the same table at 7B with matched method, forget set, learning rate and seed costs \op{ぎ} 8.8 more points on average under \refRb, with 26 higher losses, 9 lower and 1 tie (sign test $p=0.003$; Figure~\ref{fig:sharedbits}c). The reverse comparison, measuring the tables after unlearning \op{ぎ}, gives a difference of 3.5 points (12 of 18 pairs, $p=0.12$).

\paragraph{Sham-adjusted losses at 1.5B.}
At 1.5B, only 1 of 90 runs loses more than 10 points beyond its sham, and none of the three comparisons shows a relation (Figure~\ref{fig:sharedbits}, bottom row). Shared bits also track the kind of computation: \op{す}, \op{ら} and \op{ぎ} are linear in $x$ and $y$, while \op{る}, \op{な} and \op{こ} are table lookups. \op{り} and \op{ほ} are arithmetic too and share 1.33 bits with \op{ぎ}, yet do not lose, which separates the two only in part. The comparison across training histories is the one that holds the readout operator fixed.

\end{document}